RESEARCH ARTICLE

# Combinatorial grammar without lexical conservation in the Voynich codex

**Per E. Kummervold, PhD** · National Library of Norway · ORCID: 0000-0003-1007-0945

**The early-fifteenth-century Voynich manuscript (Yale University, Beinecke MS 408) contains roughly 38,000 words written in an undeciphered script across botanical, astronomical, anatomical and recipe folios [1–6]. Although five scribal hands and two statistical dialects have been distinguished [7, 8], computational analyses remain divided because word-frequency scaling and character entropies resemble natural language whereas decipherments fail [9–22]. Here, an analysis of a locked single-codex partition leaving 125 of 226 indexed pages (55.3%) unopened shows that the script reduces to eleven functional sign classes governed by a shared two-dimensional transition graph, yet its scribes systematically overwrite the remaining word-distinguishing slots to satisfy physical page layout. Unsupervised distributional clustering retains 91.9% of within-word spelling predictability at eleven classes (88.1% blind test), and a 24-link planar topology accounts for 98.3% of recurring vocabulary on unseen validation pages (97.8% blind test), unifying all five scribes along one routing gradient ($P = 2.2 \times 10^{-9}$). Across page-top headroom, wrapped right margins (38.5-fold enrichment versus 0.97-fold across 108,836 medieval Latin manuscript words [23]), vertically alternating left margins and pre-drawn illustration outlines, scribes alter or truncate load-bearing word positions without contextual recoverability, and word-boundary memory resets across every line break in all five hands. These findings indicate rule-governed visual composition rather than conservation of an encoded linguistic text.**

Radiocarbon dating of four parchment bifolia places the vellum of Beinecke MS 408 between 1404 and 1438 CE [2], and material analyses confirm iron-gall inks, mineral pigments and calfskin parchment (identified by noninvasive peptide fingerprinting [5]) consistent with early-fifteenth-century European book production [3, 4]. Across 102 surviving folios in 18 quires [4, 6], five scribes produced herbal, astronomical, balneological and starred-paragraph text [7] spanning Currier's two statistical dialects, Languages A and B [8]. Two broad interpretations have competed [9, 21]. Cipher and natural-language hypotheses cite Zipfian word scaling, low conditional character entropy [13], rigid word templates [14] and section-level vocabulary shifts [15, 18, 19], recently emulated by verbose homophonic substitution schemes such as the Naibbe cipher [22]. Non-semantic generative proposals counter that slot templates, Cardan grilles [16] or autocorrelated self-citation [17, 20] mimic surface lexical statistics without encoding language.

Neither tradition has resolved the problem because aggregate statistical similarity cannot separate an unbroken cipher from a structured generator, whereas failed decipherments are not evidence that no plaintext exists [21, 24, 25]. Unlike machine-assisted restoration of known ancient languages [26, 27], evaluating an undeciphered unique codex requires testing an operational property of communicative writing [28–31]: writers may vary ornamental allographs freely, but when physical layout competes with structural distinctions separating candidate words, they cannot routinely collapse or discard those distinctions unless surrounding context restores them.

This study tests lexical conservation directly by isolating the functional distinctions capable of bearing word contrast and then auditing how all five scribes treat those distinctions at physical boundaries of the page. Because Beinecke MS 408 is a unique historical artefact, consuming a full holdout would leave no untouched text for independent verification. After fitting and validating the structural model on 79 open pages (35.0%; 52 long-text discovery pages and 27 shorter or illustrated validation pages) and cryptographically timestamping the frozen code, given the strength of the open-set effects, only a small stratified 22-page blind subset (9.7% of the codex; 15.0% of the 147-page held-out test set, selected by deterministic hash and including four pages of an unseen scribe, Hand 4) was evaluated once in aggregate without parameter retuning. The remaining 125 test pages (55.3% of the manuscript) remain unopened throughout all structural and boundary analyses (**Fig. 1a**, **Extended Data Table 1**, **Methods** and **Supplementary Table 1**).

## Script reduces to eleven sign classes

Conventional Voynich transliterations split single pen complexes into multiple Roman letters—rendering four compound strokes in `shdaiin` (`f103r.16`) as seven ASCII symbols [10–12] (**Fig. 1b**). Operating on whole-stroke palaeographic segmentation (36 recurring sign types with $\geq 25$ occurrences across 22,996 words in the 79 open pages [12]), hierarchical clustering merges signs solely by Jensen–Shannon divergence [32] between their immediate left- and right-neighbour distributions, without visual shape features or linguistic assumptions [33, 34] (**Methods**).

Merging 36 whole-stroke signs down to `K = 11` classes retains 91.9% of within-word bigram mutual information (1.460 of 1.588 bits; 90.1% at `K = 10`, before dropping to 35.4% at `K = 5`) and transfers frozen to the 22 blind pages at 88.1% (**Fig. 1c**). At the same 11-class compression, fourteenth-century English medical recipes (72.4%) [35, 36] and Latin recipes (*Apicius*, 78.9%) [37] lose more than twice as much local spelling predictability. This plateau holds across an independent 44-shape transcription (91.9%) [11], split-stroke ASCII (90.7%), interior body lines excluding top lines and paragraph openers (92.2%), and plume-free tokens (93.3%). Separating top-rim `S` (`s`) from tall ascending "gallows" characters `K` (`k, t, p, f`) and unfolding compound crossbar "bench" ligatures (`ckh, cth, cph, cfh` into `C + K`) defines the eleven functional classes (`Q, S, O, K, C, E, D, A, Y, L, N`; **Extended Data Fig. 1**, **Supplementary Table 2** and **Methods**).

Palaeographic and distributional controls indicate that within-class variants do not carry hidden phonemic contrast (**Fig. 1d**). Across 26,716 aligned word pairs transcribed independently by five scholars [8, 9, 11, 14], 1,195 of 2,161 single-sign disagreements (55.3%) fall strictly inside the exact classes merged by the shape-blind algorithm—a 20.6-fold enrichment over the 2.7% random baseline ($P < 10^{-300}$), led by short vertical "minim" strokes (`-in` versus `-iin`), tall gallows (`k` versus `t`), loop counts (`e` versus `ee`) and bench ligatures (`ch` versus `sh`). Moreover, where unsupervised `K = 11` clustering merges vowels (`a, e, i, o, u`) in natural recipes, masked vowel identity in ambiguous minimal-pair stems is readily predicted from adjacent words under five-fold page-blocked cross-validation (+19.1% error reduction, +0.045 bits log-loss gain and +0.240 bits permutation-subtracted conditional mutual information [CMI] in Middle English, `n = 4,763`; +11.5%, +0.013 bits and +0.147 bits CMI in Latin, `n = 1,363`). Across 11,099 Voynich minimal-pair trials (`k/t`, `ch/sh`, `e/ee/eee`, `-in/-iin`, `-l/-r`), the identical predictor achieves -0.03% error reduction (+0.007 bits log-loss; +0.018 bits CMI; +0.69% and non-significant +0.018 bits CMI [$Z = +1.71$] on 924 blind trials).

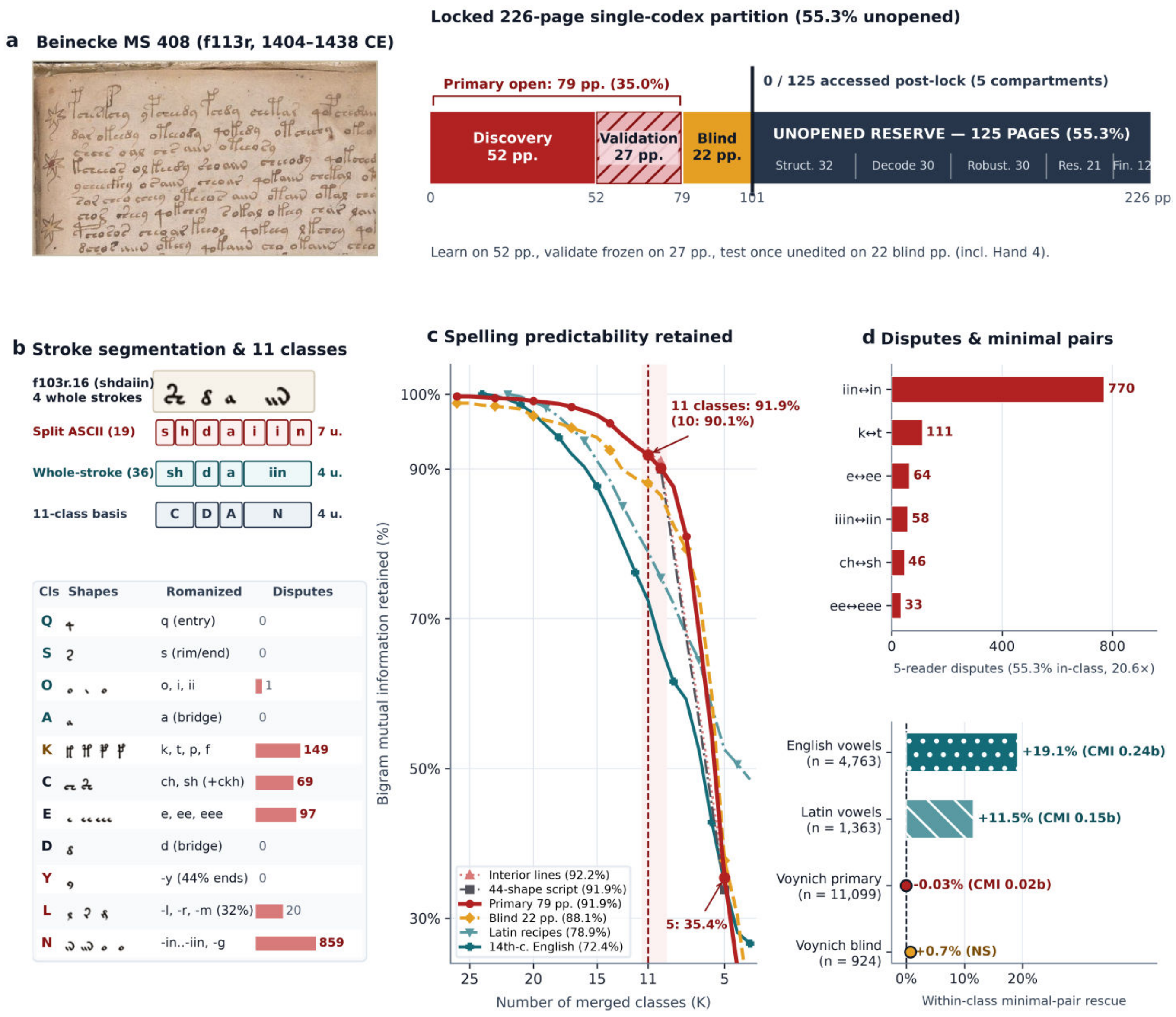

**Fig. 1 | Locked single-codex partition and unsupervised compression to eleven functional sign classes.** **a**, Isotropic (`1:1`) parchment detail from starred recipe folio `f113r` (Hand 3; vellum radiocarbon-dated to 1404–1438 CE [2]) alongside the locked 226-page codex partition (52 discovery, 27 validation and 22 blind test pages; 125 pages [55.3%] unopened post-lock across five compartments, **Methods**). **b**, Top, stroke alignment of `shdaiin` (`f103r.16`) comparing split-stroke Romanized ASCII (7 units), palaeographic whole-stroke segmentation (4 strokes) and the 11-class basis (`C·D·A·N`). Bottom, the eleven functional classes with authentic whole-stroke glyphs, Romanized equivalents and five-reader within-class palaeographic dispute counts (`n = 1,195`). **c**, Within-word bigram mutual information retained across hierarchical neighbour-divergence merges (`K = 26` to 3) on the 79 primary pages (91.9% at `K = 11`), 22 blind pages (88.1% frozen), interior-only lines (92.2%), an independent 44-shape transcription (91.9%), Latin recipes (78.9%) and fourteenth-century English medical recipes (72.4%). **d**, Top, top six within-class single-sign disagreements among five independent transcribers (55.3% within class, 20.6× over 2.7% chance). Bottom, five-fold page-blocked cross-word contextual recovery (`%` error reduction; permutation-subtracted conditional mutual information `[CMI]` in bits in parentheses) for merged minimal-pair vowels in English and Latin versus within-class variants in Voynich.

## Planar gating unifies all five scribes

Across the $11 \times 11$ within-word transition matrix (110 off-diagonal pairs across 73,270 steps in the 79 open pages), 52 directed routes (47.3%) are virtually absent ($< 0.05\%$ each; 42.7% under unrefined blind `K = 11` clustering and 47.3% on the 22 blind pages), compared with 0.0–30.0% across nine historical and typologically diverse languages [23, 35–42] (**Fig. 2a** and **Supplementary Table 3**). Word endings are similarly gated (**Fig. 2b**): five classes (`Q, K, C, E, A`), carrying 62.1% of word-interior traffic (57.2% blind), occur at $< 1\%$ of word endings (93.1% of words end on `Y, L` or `N`, plus 2.4% on `S`), yielding an interior-versus-final Jensen–Shannon divergence of 0.701 bits (0.646 bits blind) versus 0.056–0.293 bits across all nine natural languages (0.056 bits in medieval Latin manuscripts; 0.095 bits in unpointed medieval Hebrew). Two meaningful orthographic controls—positional-allograph Latin (0.974 bits) and toned Romanized Mandarin Pinyin (1.000 bits)—show that sharp ending lockout can arise in constrained scripts; transition sparsity and ending lockout therefore isolate a compact state graph rather than by themselves excluding language.

Arranging the eleven classes on a symmetric planar diagram of 19 shared chamber borders plus 5 upper-eyelid shortcut glides (`E→O`, `E→A`, `C→O`, `C→A` and `C↔Y`) yields a single primary operating rule (**Fig. 3a–c** and **Extended Data Fig. 1**): words are constructed by starting at a non-exit gate and flowing one-way toward a valid exit gate (91.3% outward across walls; 84.6% blind); once an exit gate (`Y`, `L` or `N`) is reached, the word ends (93.1% of endings). Transitions along that flow proceed by crossing a touching chamber wall (88.3% of non-self steps), gliding horizontally along the upper eyelid (5.9%, enabling frequent forms such as `C→E⇒O→L` [`cheol`] and `C→E⇒A→N` [`cheaiin`], for 94.2% combined coverage and 95.0% blind), or repeating the current class (self-transitions such as `e → ee` inside `E`). Exhaustive scoring of all $8! \times 3! = 241,920$ symmetry-distinct class placements ranks this layout #1 ($Z = +11.61$ against 3,628,800 permutations; **Methods**), and the diagram is constructible with pure fifteenth-century Euclidean compass-and-straightedge steps (**Supplementary Fig. 1**). Notably, the eight most frequent 11-class words in the primary corpus—accounting for 24.3% of all prose tokens (5,593 / 22,996)—are exclusively short, direct touching-wall paths ending immediately on `Y`, `L` or `N` (**Extended Data Fig. 2**). Two-thirds (68.3%, 53.6% blind) of the 5.8% off-graph steps follow exit class `L`, where omitted spaces fuse adjacent walks (4.0% of steps) and explain anomalous raw one-step edit similarity between neighbouring words ($Z = +6.30$ primary, +2.59 blind; attenuating across drawing gaps [7.0%] and line breaks [4.8%], and reversing to $Z = -2.56$ once `L`-fusions are split, alongside 161 uncorrected verbatim adjacent repeats such as four consecutive `qokedy` tokens on `f75r.13`; **Extended Data Fig. 3a, b**).

Without using any word dictionary, compliance on unseen recurring vocabulary rises from 88.1% (88.7% blind) on strict single-pass 24-link walks to 94.9% (93.2% blind) after two-pass `L`-exit space splitting and 98.3% (97.8% blind; 95.3% and 93.6% across all tokens including singletons) with `L→Y` suffixation and `C+K` bench ligatures, against 26.7% (29.2% blind) on length-matched line-scrambled controls (true- minus false-positive rate [Youden's J] = +71.6% and +68.5%; **Fig. 2c**). The planar graph rejects 100.0% (2,618 / 2,618) of exit-swapped word foils (versus 8.8% for a 19-slot unrolled one-dimensional model) and beats one-dimensional slot and 36–75-cell Cardan grille models by 2,175 to 13,638 bits in structural two-part minimum description length [16, 43]. As a fully probabilistic generator fitted on the 52 discovery pages and scored on the 27 validation pages (`n = 2,569` words), the 82-parameter planar walk (35,163 bits total description length) outperforms 6-position slot templates (45,156 bits, `k = 97`) and character 3-grams (39,718 bits, `k = 1,397`), while trailing an unconstrained 163-parameter dense $11 \times 11$ Markov table (33,910 bits) and 281-parameter character 2-gram (35,065 bits) (**Extended Data Fig. 3c, d**). Unconstrained synthetic walks match mean word length (4.92 versus 4.93 characters) but overdisperse word-length standard deviation (3.14 versus 1.72 characters), showing that scribes actively regulated word length atop the planar transition topology.

Crucially, Currier's A/B dialect split [8] and Davis's five hands [7] require no separate grammar (**Fig. 3d–f** and **Extended Data Table 2**). All five scribes operate the same 11-class graph (92.7–95.6% compliance), differing along one routing preference when exiting the central `C/E/K` core: Hand 1 (Currier A) routes 53.5% of exits leftward along the upper eyelid into `O` (50.1% blind, typified by `C→E⇒O→L`, `cheol/sheol`), Hands 2 and 3 (Currier B) route 87.2% and 79.5% rightward through `D` and `Y` (82.5% blind, typified by `Q→O→K→E→D→Y`, `qokeedy/qokedy`; folio Mann–Whitney $P = 2.22 \times 10^{-9}$ across 101 pages; $P = 8.40 \times 10^{-4}$ blind), and Hand 5 (28.3%) plus blind-set Hand 4 (40.2%) occupy intermediate settings. Across six macro-layout features benchmarked against 20 medieval works (including contemporary recipe collections such as Wellcome MS 5262 [44]), the text clusters closest to fifteenth-century pharmaceutical formularies (`distance 2.14`, rank #1 space-split; 2.64, rank #2 raw), yet shows flat interior low-rank word co-occurrence (`positive pointwise mutual information singular-value [PPMI SVD]` [45] $Z = +0.56$ versus +12.20 to +60.11 in table-encrypted recipes), and despite 1.51-fold local single-word echoing within paragraphs ($Z = +6.79$), yields zero four-word phrases repeated across $\geq 3$ paragraphs (`versus 213` in English and 54 in Latin recipes; **Extended Data Fig. 4**).

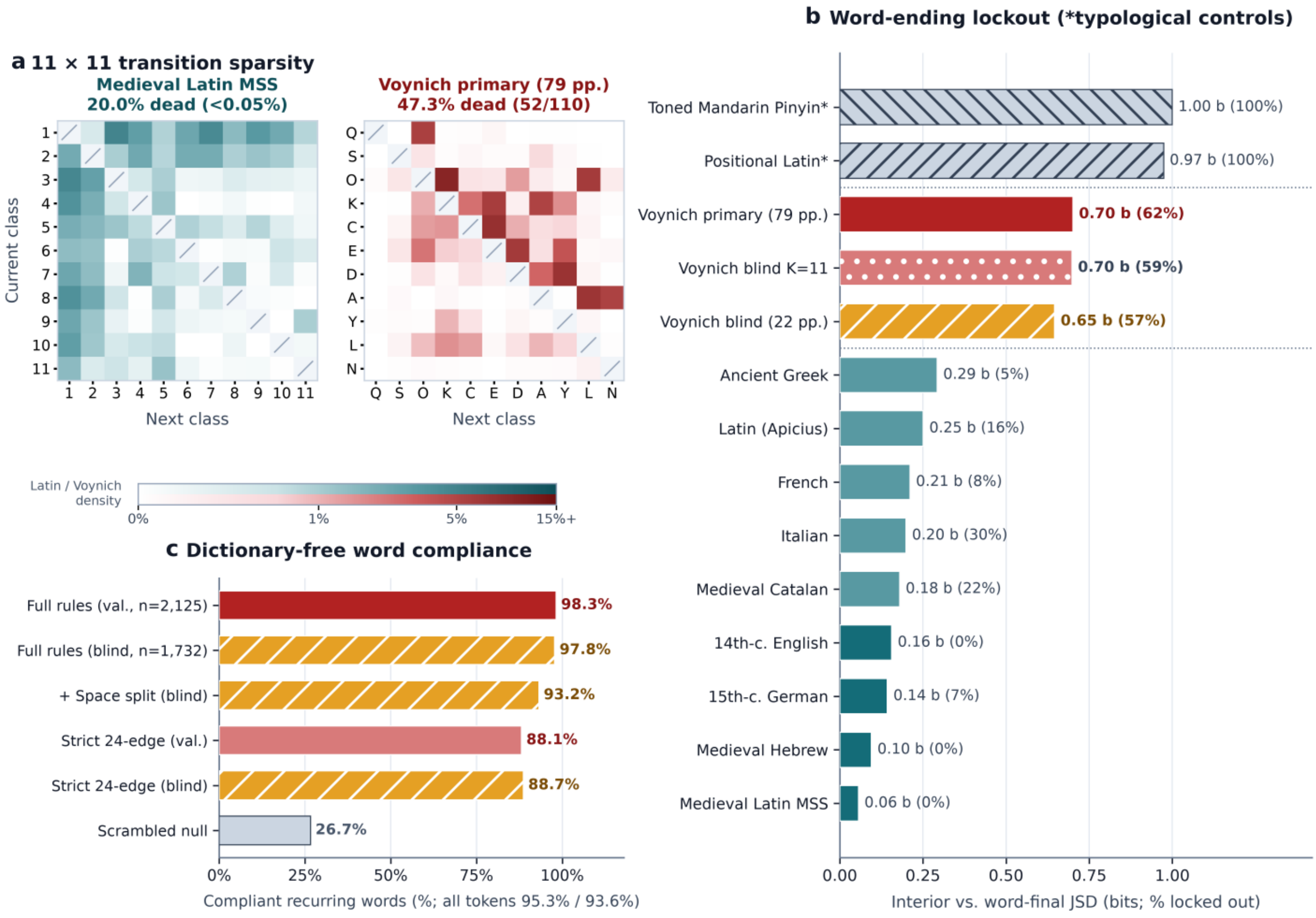

**Fig. 2 | Mechanical transition sparsity, word-ending lockout and dictionary-free compliance.** **a**, Off-diagonal 11 × 11 within-word transition density (common `log(1 + 6p)` colorbar from 0% to ≥ 15%) comparing diplomatic medieval Latin manuscripts (20.0% of 110 routes < 0.05%) against the 79 primary Voynich pages (47.3%, 52 / 110 routes < 0.05%). **b**, Jensen–Shannon divergence (bits; `%` interior traffic locked out of word endings in parentheses) between word-interior and word-final class distributions across nine natural languages (0.06–0.29 bits), Voynich (0.70 bits primary, 0.70 under unrefined blind `K = 11` clustering, 0.65 blind 22 pages), and two constrained orthographic controls (`*`: positional Latin allographs 0.97 bits; toned Mandarin Pinyin 1.00 bits). **c**, Dictionary-free word compliance on unseen recurring vocabulary across the 27 validation pages (`n = 2,125`) and 22 blind pages (`n = 1,732`) from strict single-pass 24-link walks (88.1% / 88.7%) to two-pass `L`-exit space splitting (94.9% / 93.2%) and full orthographic rules (98.3% / 97.8%; 95.3% / 93.6% across all tokens) versus length-matched line-scrambled controls (26.7%).

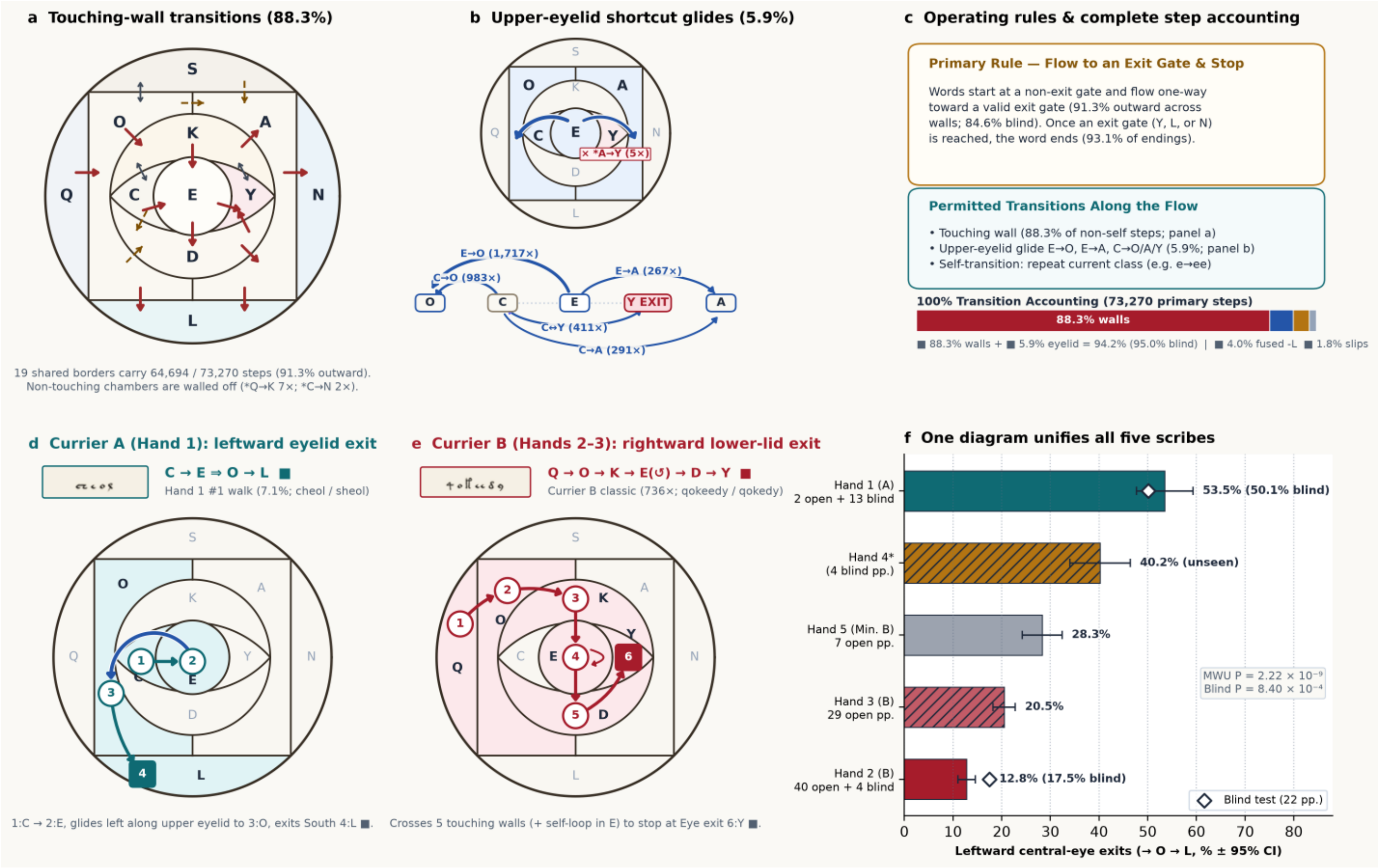

**Fig. 3 | Planar 11-class transition topology, operating rules, representative dialect walks and five-scribe unity.** **a**, Touching-wall transition topology (19 shared chamber borders carrying 64,694 / 73,270 primary steps [88.3%], 91.3% flowing outward toward exit gates `Y`, `L` and `N`). **b**, Upper-eyelid shortcut glides (`E→O`, `E→A`, `C→O`, `C→A` and `C↔Y`, 5.9% of steps; shortcut counts printed below, with backward `*A→Y` occurring 5×), bringing primary raw step coverage to 94.2% (95.0% blind). **c**, Primary operating rule (start at a non-exit gate, flow one-way to an exit gate and stop, 93.1% of endings), permitted move classes (touching wall, upper-eyelid glide, self-transition) and 100% transition accounting (4.0% omitted `L`-spaces, 1.8% residual slips). **d**, Currier A (Hand 1 #1 walk, 7.1%): `C→E⇒O→L` (`cheol/sheol`) gliding leftward along the upper eyelid to south exit `L`. **e**, Currier B (Hands 2–3 classic, 736×): `Q→O→K→E(↺)→D→Y` (`qokeedy/qokedy`) stepping strictly across touching walls to eye exit `Y`. **f**, Percentage of central-core exits routed leftward into `O` (± 95% Wilson CI; bars show primary `open` pages `[Hand 1: 2; Hand 2: 40; Hand 3: 29; Hand 5: 7]`; `◇` = 22 blind pages `[Hand 1: 13; Hand 2: 4; Hand 4*: 4]`; MWU $P = 2.22 \times 10^{-9}$, blind $P = 8.40 \times 10^{-4}$).

## Position-blind maps track page edges

A strictly position-blind single-word classifier, locked on the 52 discovery pages (`SHA-256` frozen before inspecting spatial coordinates; **Methods**), tests on the physical parchment whether failures of unique 11-class reconstruction cluster where writing meets layout constraints. Using only a word's character string—with zero access to page, line, margin or illustration coordinates—the classifier assigns every prose word (22,851 optically boxed tokens across 78 aligned scans) to direct unmodified walks (unboxed green, 68.4% on 27 unseen validation pages), uniquely recoverable modifications (unboxed blue `[B]`, 21.2%), multi-class ambiguous collisions (amber `[Y]`, 5.2%, where `p/f` plumes or `-m/-g` curls match two or more distinct attested 11-class sequences), or exitless partial walks (crimson `[R]`, 2.4%, halting on an interior state before reaching any exit class), leaving 2.9% unresolved forms (**Fig. 4a** and **Extended Data Figs. 5–7**).

Projecting these position-blind classifications onto the 27 unseen validation folios reveals a sharp spatial dissociation (**Fig. 4b**). In quiet line interiors, amber `[Y]` collisions occur at 1.63% and crimson `[R]` exitless stubs at 1.85%. Without rule retuning, `[Y]` surges 9.6- to 16.9-fold at open parchment margins—reaching 12.15% on page-top Line 1 mid-line words (`Cochran–Mantel–Haenszel odds ratio [CMH OR] = 9.59`, permutation $P \leq 1.0 \times 10^{-4}$), 19.30% on paragraph openers (CMH OR = 16.93, $P \leq 1.0 \times 10^{-4}$) and 20.60% at wrapped right margins (CMH OR = 11.77, $P \leq 1.0 \times 10^{-4}$; mean 1.39 bits ambiguity per collision)—but stays flat before interior drawing outlines (2.63%, CMH OR = 0.93). Conversely, crimson `[R]` exitless stubs stay low at open top and right edges (2.62–3.31%) but rise among mid-line contexts to 3.95% (`n = 152`) immediately before pre-drawn botanical outlines (CMH OR = 3.04, compared with small-sample paragraph openers at 5.26%, 3 / 57; **Fig. 4b**). Non-canonical gallows insertions that violate raw walk syntax (`[B]` when uniquely removable) share the top-line concentration (46.7% versus 14.7% on validation paragraph top lines, 3.17×, $P = 0.0034$; discovery $P = 8.4 \times 10^{-9}$) of surface-legal `[Y]` plumes (76.6%, 5.20×), and progressive grammar refinement on discovery sharpens unseen validation `[Y]` edge enrichment from 0.00× to 5.79× (**Extended Data Fig. 5c, e**).

Because tall plumes expand a word's own bounding box upward and wide endings extend it rightward, exogenous coordinate controls recompute overhead headroom strictly from non-gallows baselines on the same line and right-wall room strictly from the *preceding* word's right edge across all 78 aligned scans (**Fig. 4c** and **Methods**). On the 27 unseen validation pages, mid-line `p/f` plumes rise 4.19-fold when exogenous headroom exceeds `40 px` versus ≤ 20 px (6.35% versus 1.51%, $P = 1.26 \times 10^{-4}$; $P = 0.0013$ excluding paragraph openers, operating as a high-versus-low headroom contrast with a non-monotonic 10.92% sub-paragraph peak at `13–28 px`; **Extended Data Fig. 5d**). Independently, `−m/−g` curls rise 15.87-fold when the preceding word leaves ≤ 90 px to the right wall versus > 160 px (15.81% versus 1.00%, $P = 1.38 \times 10^{-26}$). Within `0–12 px` of unpainted iron-gall illustration quill outlines (7 illustrated scans, 1,131 boxes), pure `[R]` stubs double to 3.80% (2.29× over 1.66% open-line baseline > 40 px; 18.18% versus 3.90% pooling `[Y]` and `[R]`/unresolved tokens).

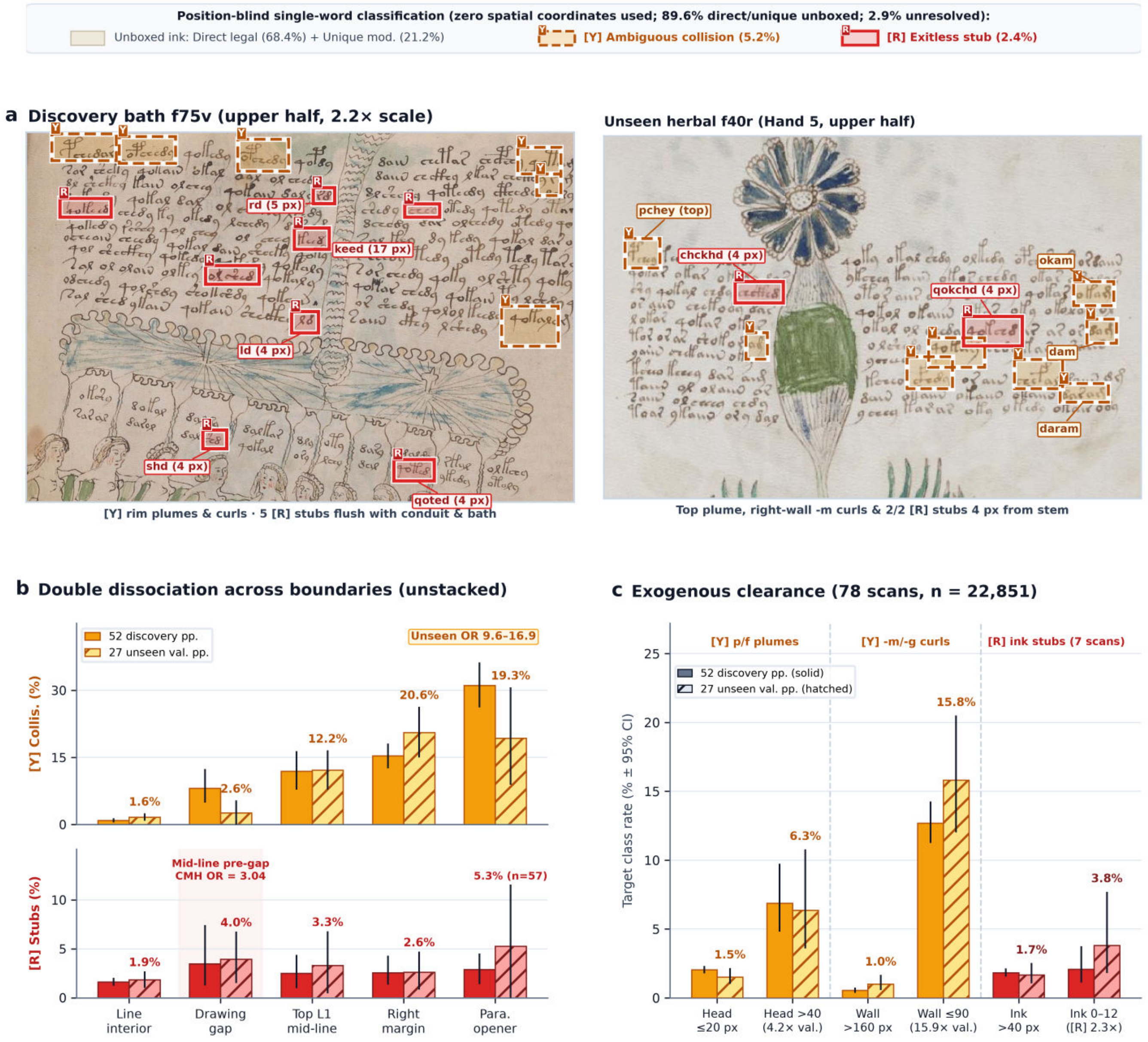

**Fig. 4 | Position-blind signal-only manuscript overlays, spatial double dissociation and exogenous physical clearance.** **a**, Zoomed (2.2× scale) upper-half position-blind overlays (`SHA-256` frozen on 52 discovery pages; zero spatial inputs) on discovery folio `f75v` (Hand 2, left; native high-resolution scan) and unseen validation folio `f40r` (Hand 5, right). Unboxed parchment ink marks 89.6% direct/unique tokens (2.9% unresolved), isolating multi-class ambiguous `[Y]` collisions (amber long-dash + corner badge) along top rims and right walls and exitless `[R]` stubs (crimson solid + corner badge) halting `4–17 px` before bath conduits and the botanical stem (`chckhd`, `qokchd`). **b**, Unstacked two-track double dissociation across 52 discovery (`n = 20,490`, solid) and 27 unseen validation (`n = 2,569`, hatched) pages (± 95% folio-cluster bootstrap CI): `[Y]` collisions (top) surge at open margins (OR = 9.6–16.9) while `[R]` stubs (bottom) rise among mid-line contexts before drawing gaps (4.0%, CMH OR = 3.04; small-sample paragraph openers 5.3%, `n = 57`). **c**, Exogenous clearance across 78 aligned scans (`n = 22,851`; ± 95% Wilson CI): non-gallows baseline headroom (≤ 20 vs > 40 px, 4.2× val.), preceding-word right-wall room (> 160 vs ≤ 90 px, 15.9× val.) and 7-scan unpainted quill distance (> 40 vs `0–12 px`, 2.3× `[R]` stubs).

## Boundaries override word-coding slots

Across raw surface words, 99.4% of single-word Shannon entropy (9.76 of 9.82 bits; 7.73 bits after 11-class compression) decomposes into order-independent unique conditional entropies across four structural slots—opener (0.80 bits), tall `K`-class presence (0.74 bits), core path (3.07 bits) and exit class (1.88 bits; 6.49 bits unique total)—plus 3.27 bits of shared inter-slot mutual information (**Fig. 5a**). Progressive confound-eliminating decompositions across **Fig. 5a–e** show that page boundaries and pre-drawn illustration outlines systematically override all four positions—whereas pouring fourteenth-century English medical recipes into the exact Voynich line lengths and illustration gap coordinates produces zero spurious boundary shifts (composite signed $Z = +0.07$ versus Voynich $+20.3$ primary and $+5.3$ blind; **Extended Data Fig. 8g** and **Supplementary Note 1**).

First, extending earlier observations of top-line gallows enrichment [8, 9], along page-top Line 1 (excluding paragraph-initial Word 1 across 16,832 mid-line words), tall plumed loops `p/f` jump 23.2-fold from 1.2% on interior lines to 27.2% (+26.0 percentage points, folio Wilcoxon $P = 1.31 \times 10^{-11}$; +16.6 percentage points [17.8%] across all 485 paragraph top lines, $P = 1.68 \times 10^{-14}$, quire 95% CI `[+14.9, +25.5]`; blind +19.4 percentage points, $P = 0.0020$; **Fig. 5a**). Rather than merely ornamenting existing `k/t` signs (`K → K`), `p/f` expansion draws down *both* plain `k` (33.3% → 17.5%, -15.7 percentage points, $P = 1.55 \times 10^{-16}$) and gallows-free words (49.9% → 39.0%, -10.9 percentage points, $P = 2.99 \times 10^{-7}$) within each individual scribe (**Extended Data Fig. 8a**). Kitagawa–Oaxaca decomposition confirms that 83.2% of this surge reflects within-stem conversion (CMH OR = 29.7, $P = 1.8 \times 10^{-73}$), merging attested minimal pairs on the same folio (`qokaiin`, `qotaiin` and `qoaiin` into `qopaiin` on `f114r.42`), while `p` versus `f` shows no stem selectivity (71.4% versus 72.7% on `k`-dominant frames, $P = 0.89$; 95% CI `[−12.4, +9.8]` percentage points).

Second, quantifying Currier's line-final anomalies [8, 21], at wrapped right margins (75 / 79 pages, $P = 3.75 \times 10^{-14}$), curled finals `−m/−g` jump 38.5-fold (0.6% → 23.5%; blind 12.1-fold, $P = 3.26 \times 10^{-4}$), holding across every fixed word length from 2 to ≥ 7 characters (19.9–39.0×) but receding on short paragraph-final lines (8.4% versus 23.5%, $P = 1.38 \times 10^{-6}$; **Fig. 5b**, **Extended Data Fig. 8c** and **Supplementary Table 4**). Across 108,836 unexpanded words in 27 diplomatic medieval Latin manuscripts [23, 38], suspension marks show no right-margin surge (35.8% mid-line versus 34.6% line-end, 0.97×) and preserve 4.23 root letters, whereas 28.6% of Voynich `−m/−g` tokens leave ≤ 2 root characters, 96.0% of the margin shift occurs within identical stems (CMH OR = 47.3, $P < 10^{-300}$; merging `al, aiin, ar, ain` into `am` on `f111r`), and `−m` drops the preceding vowel 15.5-fold. When ambiguous endings are masked, adjacent words rescue +21.6% of errors in Latin recipes (+10.5 percentage points in a from-scratch L2-regularized multinomial logistic model) and +19.0% in English recipes, versus 0.3% in page-blocked Voynich cross-validation (0.0% on 569 blind trials) and +1.68 percentage points (95% CI `[−0.80, +4.40]`) on held-out validation (`n = 475`), where two one-sided equivalence testing (`TOST`, `α = 0.05`) excludes contextual recovery above 3.95 percentage points (**Fig. 5c** and **Extended Data Fig. 8e**).

Third, along the left margin (**Fig. 5d**), a line starting with `qo−` (`Q−O`) suppresses `qo−` on the next line 3.1-fold (19.8% → 6.3%, -13.4 percentage points, $P = 3.34 \times 10^{-8}$; overall anti-duplication Z = -6.86, extreme across 0 / 198 control texts; blind Z = -2.33), rebounding at `Lag 2` (Z = +3.40) in a visual checkerboard absent from Latin and Byzantine Greek [46] manuscripts (**Extended Data Fig. 8b**) while swapping `qo−` into `ch/sh−` (+17.4 percentage points). Standalone diagram and plant labels (`n = 207`) independently show a 5.3-fold collapse in `Q−O` openers (3.4% versus 17.9% in prose and 32.5% after `−Y`; Fisher $P = 2.0 \times 10^{-10}$, which in isolation could reflect bare nominal labels), yet 96.2% of specific label types (5 / 133 matches, Z = +0.41 versus folio-shuffled null) never appear in the running prose on their own page despite 55.6% cross-section overlap in stripped stems (**Extended Data Fig. 8f**). Fourth, where lines meet pre-drawn botanical or anatomical ink outlines subsequently washed with pigment [3, 4], 16 of 18 strictly non-exit pre-gap stubs (88.9%, $P = 1.14 \times 10^{-6}$; 29 / 33 [87.9%, $P = 6.34 \times 10^{-11}$] including single-character `s` stubs, and 8 / 8 stubs of ≥ 3 characters in the 79 open pages, such as the 5 / 5-reader unanimous cutoff `keed ↔ sol` on `f75v.12`; **Fig. 5e** and **Supplementary Table 5**) never rejoin the following word to form an attested compound, while post-gap words independently double their ≤ 3-character rate (35.9% versus 17.3% mid-line, 2.08×, $P = 4.26 \times 10^{-8}$; blind 2.01×, $P = 8.09 \times 10^{-4}$; **Extended Data Fig. 6**).

These findings bound single-word codebooks (**Fig. 5f**). If all four slots encode lexical meaning, physical margin overwrites (5.1%) and within-line carryover (10.5%; 15.0% deduplicated, 3,440 words) alter words across 76.3% of multi-line paragraphs alongside 161 uncorrected verbatim word stutters (0 deletion marks across 22,996 words). If layout-sensitive and context-silent distinctions are instead excused as cipher nulls, single-word effective vocabulary (`2^H`) drops by > 90% from 901.9 to 83.9 (77.4 four-slot; 40.4 split-frame; blind 82.8 and 48.5), well below collapsed English (247.0–375.4) and Latin (327.5) recipes. Because multi-word sequences still carry 6.73 smoothed bigram (Kneser–Ney) bits per word (63.99 bits per line versus 68.91 in Latin; **Extended Data Fig. 8d**), and verbose homophonic dispersion (*Naibbe* [22]) can dilute raw word-pair context rescue, closing multi-word ciphers requires testing sequence continuity across line breaks.

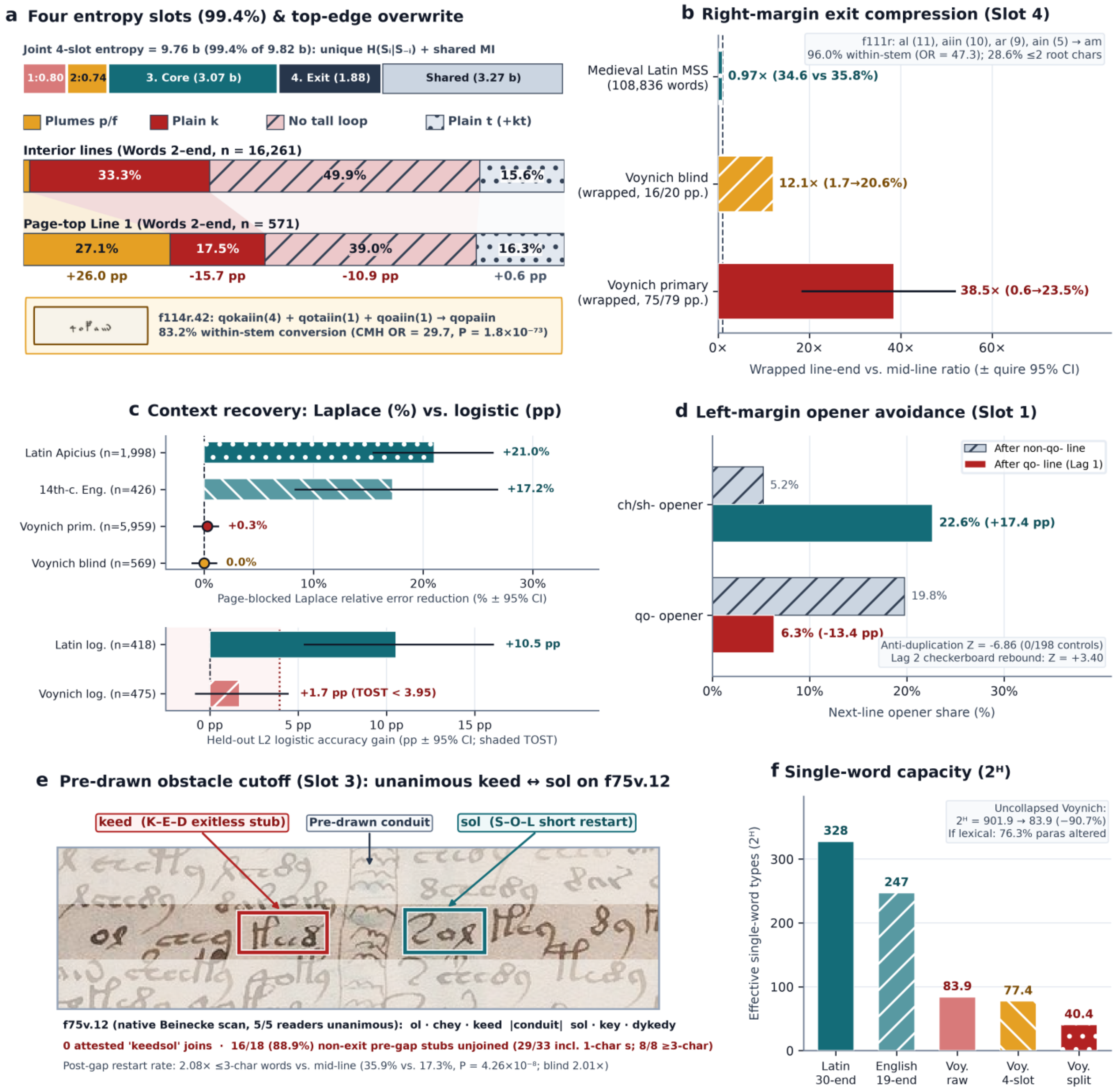

**Fig. 5 | Layout-driven overwrites across four word-coding slots and single-word capacity collapse.** **a**, Top, joint four-slot entropy (9.76 bits, 99.4% of 9.82 bits) partitioned into unique conditional entropies `H(S_i | S_{−i})` (6.49 bits) plus shared inter-slot mutual information (3.27 bits). Middle, 100%-stacked mid-line conservation (`Word 1` excluded) showing page-top `p/f` plumes (+26.0 pp, $P = 1.31 \times 10^{-11}$) drawing down plain `k` (-15.7 pp) and gallows-free stems (-10.9 pp). Bottom, `f114r.42` collision (83.2% within-stem, CMH OR = 29.7). **b**, Wrapped right-margin `−m/−g` enrichment (± 95% quire bootstrap CI) across primary (38.5×) and blind (12.1×) Voynich pages versus 108,836 medieval Latin manuscript words (0.97×; 96.0% within-stem, CMH OR = 47.3). **c**, Contextual recovery on separate unit axes (± 95% blocked CI): top, page-blocked Laplace relative error reduction (+21.0% Latin, +17.2% English vs +0.3% primary and 0.0% blind Voynich); bottom, held-out L2 logistic accuracy gain (+10.5 pp Latin vs +1.7 pp Voynich, 90% TOST bound < 3.95 pp shaded). **d**, Left-margin opener redistribution after `qo−` (-13.4 pp vs +17.4 pp `ch/sh−`; Z = -6.86, 0 / 198 controls; `Lag 2` +3.40). **e**, Native scan of `f75v.12` (5 / 5 readers unanimous; flanking lines dimmed): exitless stub `keed` (`K–E–D`) halting before a painted conduit before short restart `sol` (`S–O–L`; 16 / 18 non-exit stubs unjoined; 2.08× post-gap restarts). **f**, Single-word effective vocabulary (`2^H`) collapsing > 90% from 901.9 to 83.9 / 77.4 / 40.4 versus Latin (327.5) and English (247.0).

## Lines reset and rival ciphers fail

In continuous prose, shorthand or verbose multi-word ciphers where single plaintext units span multiple tokens [22], syntactic and cipher-state dependencies persist when a sentence wraps across a physical line break inside a paragraph. Confirming and quantifying earlier observations that the physical line operates as a functional unit resetting across line breaks [8, 14, 20, 21], permutation-subtracted mutual information (`B = 400` and `B = 2,000` within-page shuffles; **Methods**) reveals the opposite pattern in MS 408 (**Fig. 6**). Inside unbroken lines (20,342 primary and 1,976 blind adjacent pairs), every scribe shows strong coupling between a word's exit class and the next word's entry class (Z = +34.7 to +219.3 across Hands 1–3 and 5, and Z = +3.2 on four blind Hand 4 pages; pooled Z = +343.6, blind Z = +28.3), driven by within-line `-y → qo-` (2.4–5.4×) and `-s → a-` (14–45%) carryover (**Fig. 6a, b**).

Across paragraph-internal line wraps (1,982 primary and 244 blind breaks), cross-word coupling drops to statistical indistinguishability from the within-page shuffle null in every hand (Z = -2.41 to +1.28; pooled `B = 2,000` Z = +0.07, P = 0.443; blind Z = +0.37), whereas 83 physical medieval Latin manuscripts (Z = +17.6), 44 Byzantine Greek folios (Z = +9.0) and English recipes (Z = +10.2) preserve continuity across line breaks (**Fig. 6a**). Scale-invariance checks across the same line breaks confirm that 1-character (Z = +1.64 primary, -0.80 blind), 2-character (+0.30, +0.05) and top-100 word transitions (-0.92, +0.08) likewise stay within baseline shuffle noise (`|Z| < 2`), unlike Latin (+18.88, +63.36, +5.77) and Greek (+8.98, +6.62, +3.17; **Fig. 6c**), with 80% dilution power once ≥ 34.4% of within-line coupling survives (**Extended Data Fig. 8e**). Across mid-line illustration gaps, `-y → qo-` attenuates to 9.6% (10 / 104 versus 4.8% post-non-`-y`, P = 0.27).

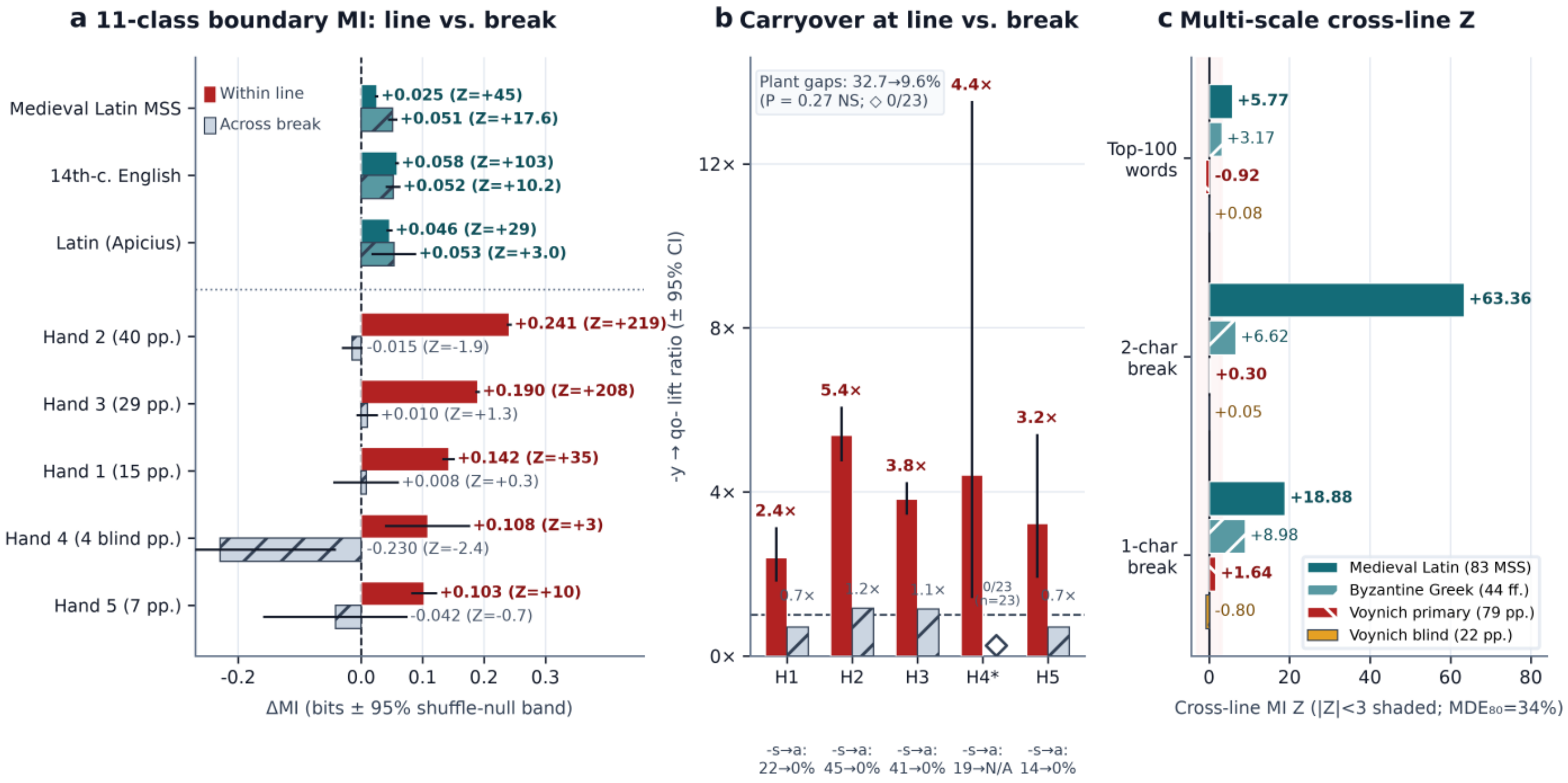

**Fig. 6 | Within-line motor carryover and multi-scale absence of positive line-break coupling across all five hands.** **a**, Permutation-subtracted 11-class word-boundary mutual information (`ΔMI` in bits ± 95% within-page shuffle-null band; `Z`-scores labelled) comparing adjacent words inside unbroken lines (solid bars) against line-final-to-next-line-initial pairs within the same paragraph (hatched bars) across Davis Hands 1–5 (including four blind-set Hand 4 pages) and three medieval manuscript and recipe benchmarks. **b**, Sequential carryover ratios (`-y → qo-` lift ± 95% Katz CI; `◇` = 0 / 23 events on small-`n` blind Hand 4; `-s → a-` transition percentages printed below each hand) inside unbroken lines versus across paragraph-internal line breaks (`H4*` evaluated strictly on the 22 blind pages). **c**, Multi-scale cross-line mutual information `Z`-scores at 1-character, 2-character and top-100 whole-word granularity across medieval Latin (83 manuscripts), Byzantine Greek (44 folios), primary Voynich (79 pages) and blind Voynich (22 pages; shaded band marks `|Z| < 3`; 80% dilution detection threshold $MDE_{80}$ = 34.4%).

Passing six competing models unchanged through the same ten-metric pipeline shows why no single message-preserving scheme accounts for the combined evidence (**Table 1**). Greshko's verbose *Naibbe* cipher [22] and Timm and Schinner's non-semantic self-citation generator [20] both match 11-class compression (89.1%, 94.5%) and planar walk acceptance (92.3%, 95.6%). *Naibbe*, however, leaks interior lexical co-occurrence (PPMI Z = +5.66) and produces none of the margin overwrites or strong within-line carryover. By contrast, evaluated on its native 29-line pages, Timm and Schinner's self-citation output reproduces top-line `p/f` enrichment (+12.1 percentage points), right-margin `-m/-g` enrichment (9.47×) and qualitative within-line coupling resetting across line breaks (+9.19 to -1.00), yet diverges in left-margin sign (positive vertical duplication Z = +3.32 rather than MS 408 anti-duplication -4.59) and in within-line coupling magnitude (+9.19 versus +262.8, alongside flat interior co-occurrence PPMI Z = -1.05). Positional-allograph Latin with a dedicated line-end curl matches right-margin enrichment (> 100×) in isolation, yet fails 11-class compression (66.5%) and leaks 55 four-word phrases and cross-line syntax (Z = +3.38), as does a direct planar recipe cipher (175 phrases, PPMI Z = +9.53, break Z = +2.45). Embedding isolated cipher tokens every fifth word (20% payload, 80% memoryless planar filler) evades lexical co-occurrence and cross-line tests by construction, yet lacks boundary overwrites and within-line carryover ($Z = +0.91$); even if its filler stream were retrofitted with surface margin habits, any multi-token cipher spanning line wraps would remain blocked by **Fig. 6** unless cipher state itself stopped and restarted at every margin.

**Table 1 | Uniform adversarial evaluation of Beinecke MS 408 against five competing cipher, linguistic and generative models**

| System (7.7k–23k words) | K = 11 MI (%) | Dead pairs (%) | End JSD (bits) | Planar pass (%) | Interior PPMI Z | 4-word phrases | Top p/f (pp) | Right-end curl (×) | Left Lag-1 Z | Break Z *(within-line)* |
|---|---|---|---|---|---|---|---|---|---|---|
| **Voynich primary (79 pp.)** | 90.7 | 53.6 | 0.70 | 96.6 | **+0.82** | **0** | **+16.6** | **30.1×** | **-4.59** | **+1.65** *(+262.8)* |
| **Verbose cipher (*Naibbe* [22])** | 89.1 | 48.2 | 0.63 | 92.3 | +5.66 | 0 | -0.37 | 1.02× | -2.55 | -0.67 *(+3.91)* |
| **Self-citation (Timm–Schinner [20])** | 94.5 | 55.5 | 0.63 | 95.6 | -1.05 | 0 | +12.1 | 9.47× | +3.32 | -1.00 *(+9.19)* |
| **Positional-allograph Latin** | 66.5 | 26.4 | 0.98 | – | +2.90 | 55 | – | >100× | +1.02 | +3.38 *(+31.2)* |
| **Meaningful planar cipher** | 92.1 | 57.3 | 0.80 | 100.0 | +9.53 | 175 | +0.71 | 1.36× | +1.55 | +2.45 *(+23.7)* |
| **Sparse 1-in-5 payload (20%)** | 91.0 | 54.6 | 0.72 | 97.0 | -1.48 | 0 | -0.74 | 0.93× | -0.42 | -0.06 *(+0.91)* |

*Note: All six corpora are evaluated in uniform unsplit all-line Romanized European Voynich Alphabet (`EVA`) surface format (`–` denotes non-Voynich alphabet), accounting for nominal differences from whole-stroke wrapped-line metrics in `Figs. 1–6`; Timm and Schinner's generator output [20] is scored with its native 29-line page breaks preserved.*

These results separate structural generation from lexical conservation in Beinecke MS 408 and unify nine longstanding empirical anomalies (**Supplementary Note 3**). Beneath thirty-six whole-stroke signs lies an economical eleven-class planar grammar operated across five scribes who produced convincing formulary layout and generated Currier's A/B dialects via one routing preference—nearly a century before published Renaissance grille ciphers and five centuries before formal Markov models. Yet wherever that grammar meets physical page edges or pre-drawn illustration outlines, layout-associated alterations systematically override the remaining word-distinguishing slots—converting minimal-pair stems into top-margin plumes and right-margin curls, alternating left-margin openers, halting walks before drawings and resetting sequential carryover at every line break—consistent with production in which graphic layout governed word form without requiring conservation of an encoded message.

Clear boundaries remain (**Supplementary Note 2**). This planar diagram reconstructs the shared transition topology—outperforming slot templates and Cardan grilles while trailing a dense $11 \times 11$ Markov table in raw likelihood and requiring external word-length regulation—not proof of a physical circular wheel rather than a compact chart or memorized rule set. Statistical equivalence and dilution bounds ($< 3.95$ percentage points contextual ending recovery; $< 34.4\%$ cross-line coupling) also cannot exclude isolated mnemonic labels, non-Voynich marginalia or ultra-sparse steganography below detection power. The 125 unopened pages (55.3% of the codex) provide a clean prospective test: the `SHA-256`-locked 11-class tree, 24-link grammar, position-blind four-class classifier and per-hand line-break reset predictions are published with deterministic verification code for independent evaluation on the unopened majority of the manuscript (**Supplementary Note 4**).

# Methods

## Corpus partition, chronological audit trail and unopened holdout

Because Beinecke MS 408 (102 surviving folios across 18 quires; 226 indexed text-bearing pages in `IVTFF v2.0` [4, 11]) is a unique historical codex, a locked folio partition divided the manuscript into an open working corpus (79 pages, 35.0%) and a held-out test corpus (147 pages, 65.0%) before structural optimization (**Supplementary Table 1**):

1. **Primary open corpus (79 pages, 35.0%):** Divided into 52 discovery pages (comprising the 52 longest prose pages at the ≥ 0.75 character-count quantile, ~394 words per page, predominantly Hands 2 and 3, used for clustering, planar topology discovery, transformation rule specification and classifier training) and 27 internal validation pages (~94 words per page across shorter herbal and illustrated pages, used for frozen dictionary-free compliance, position-blind four-class spatial generalization, generative `MDL` and logistic `TOST` equivalence). Every named folio, word crop and single-page plate in this paper and its Supplementary Information derives exclusively from these 79 open pages.
2. **Evaluated blind test subset (22 pages, 9.7% of the codex; 15.0% of the 147-page test set):** Rather than consuming the entire 147-page holdout, given the strength of the discovery and validation effects, only a fixed 22-page blind verification slice—comprising 12 held-out evaluation pages plus 10 reserve pages selected by deterministic metadata-only `SHA-256` hash to cover Hand 1 (13 pages total) and previously unseen Hand 4 (4 pages versus 0 in the 79 open pages; 2,369 `STA1` prose tokens across 21 prose-bearing pages plus 1 label-only page)—was evaluated once in aggregate after cryptographic timestamping. Zero individual blind-subset folio names, examples or crops are cited in this manuscript.
3. **Unopened holdout (125 pages, 55.3% of the codex; 85.0% of the 147-page test set):** Five locked compartments (32 structural, 30 decode, 30 robustness, 21 reserve and 12 final holdout pages). Prior to locking the July–August 2026 partition manifests, these pages contributed only to preliminary non-structural corpus-wide counts; throughout all 11-class, planar-topology, four-class overlay and boundary analyses reported here, automated runtime guards confirm that the unopened holdout directory remains empty and 0 of the 125 pages were parsed or accessed.

Chronological execution followed three stages: (i) core 11-class clustering, 24-link planar topology and Currier A/B routing were cryptographically certified on 6 December 2026 (`2026-12-06T17:51:00Z`) across six trusted `RFC 3161` Timestamp Authorities (DigiCert et al.) and evaluated in a single unedited pass on the 22-page blind subset; (ii) frozen boundary-overwrite, Laplace context-rescue and per-hand line-break reset metrics learned on the 79 open pages were transferred once in aggregate to the 22 blind pages without retuning; and (iii) subsequent adversarial hardening analyses—position-blind four-class optical mapping, exogenous baseline coordinates, probabilistic generative `MDL`, six-model benchmarking, Kneser–Ney sequence entropy and `L2` logistic `TOST` equivalence—were fitted strictly on the 52 discovery pages and evaluated out-of-sample on the 27 validation pages with zero further queries to the 22 blind pages.

Running-prose tokens (`@P`, `+P`, `=P` locus tags in `IVTFF`) were separated from standalone diagram and plant labels (`@L` and `&L`, `n = 207` across the 79 open pages). Archive denominators reconcile exactly: whole-stroke `STA1` (`RF1b`) contains 22,996 open-set prose tokens (73,270 steps; 461 tokens on `f115r` lack a Davis 1–5 hand assignment, leaving 22,535 hand-assigned tokens); the five-reader `LSI` `EVA` edition (`;H` primary witness) contains 23,082 open-set prose tokens (20,507 discovery + 2,575 validation), of which 23,059 (20,490 + 2,569) contain no uncertain or illegible glyph readings (flagged as uncertain in the `IVTFF` transcription) and 22,851 (20,282 + 2,569) align to optical word boxes across 78 / 79 scans (`f57r` absent from the external XML coordinate index).

## Transliteration systems and historical control corpora

Primary structural analyses operate on René Zandbergen's stroke-faithful `STA1` (`RF1b.txt`, v1.03) [12], encoding single pen complexes (`ch = K1`, `sh = L1`, `iin = G1`, benched gallows `ckh/cth/cph/cfh = U1/U2/T1/T2`) as atomic tokens (36 types with ≥ 25 occurrences across the 79 open pages plus 3 rare variants). Cross-alphabet invariance was verified on split-stroke Romanized `EVA` (created by G. Landini, R. Zandbergen and J. Guy; `LSI_ivtff_0d.txt` [10, 11]) and Glen Claston's 44-glyph `v101` (`GC2a-n.txt` [11]). Multi-reader palaeographic agreement was audited across 26,716 aligned token pairs from five independent `LSI` witnesses: Takeshi Takahashi (`H`), William Friedman's First Study Group (`F`, digitized by J. Reeds, J. Gillogly and J. Guy), Prescott Currier (`C`), John Grove (`V`) and Jorge Stolfi (`U`) [8, 9, 11, 14].

Historical and typological control corpora comprise: (1) CATMuS/HTRomance Medieval Latin diplomatic manuscripts (27 abbreviation-preserving manuscripts totalling 108,836 unexpanded words for line-end suspension tests, and 83 physical line-wrapped manuscripts totalling 25,410 words for cross-line memory and left-margin lag tests; `zenodo.8288817` [23, 38]); (2) 44 Byzantine Greek manuscript folios (Stavronikita Collection No. 114, `zenodo.5578251` [46]); (3) fifteenth-century Early New High German *Nuremberg Letterbooks* (`zenodo.13881575` [39]); (4) unpointed Medieval Hebrew *Sofer Mahir* (`Cambridge Add. 470` `ALTO`, 15,007 words [40]); (5) fourteenth-century Middle English medical formularies (*Henslow MS*, 16,805 base words; 23,000-word window with 16 additional Middle English works across six genres [35, 36]); (6) Classical/Late Latin *Apicius* (*De Re Coquinaria*, 15,498 archive words; 7,680-word matched window, plus Isidore and William of Tyre [37]); (7) Medieval Catalan *Llibre dels Fets* (`zenodo.5615759` [42]) and HTRomance Medieval French, Spanish and Italian manuscripts [23]; (8) Universal Dependencies `v2.17` Italian, French and Ancient Greek prose [41]; and (9) two synthetic typological boundary controls—*Apicius* rewritten with strict positional Latin allographs and toned Romanized Mandarin Pinyin (23,000 words, 1–4 tone finals).

### Unsupervised neighbour-JSD clustering and minimal-pair tests

For each sign $x$ in an alphabet $V$ (excluding word-boundary markers from $V$, with boundary invariance verified when word-edge transitions are omitted), agglomerative clustering estimates smoothed ($\varepsilon = 10^{-9}$) left-neighbour $P_L(\cdot \mid x)$ and right-neighbour $P_R(\cdot \mid x)$ distributions across the 79 open pages and greedily merges $(u, v)$ minimizing mass-weighted Jensen–Shannon cost [32–34]:

$$\text{Cost}(u, v) = (p(u) + p(v)) \cdot 0.5 \cdot [\text{JSD}(P_L(\cdot \mid u) \parallel P_L(\cdot \mid v)) + \text{JSD}(P_R(\cdot \mid u) \parallel P_R(\cdot \mid v))]$$

Retained local spelling predictability $I_K(X_t; X_{t+1}) / I_{|V|}(X_t; X_{t+1})$ was evaluated across the 79 open pages (91.9% at $K = 11$, 90.1% at $K = 10$), out-of-sample from the 52 discovery pages onto the 27 validation pages (90.7% at $K = 11$), and frozen on the 22 blind pages (88.1%). In pure blind clustering (42.7% dead $11 \times 11$ routes), $K = 10$ merges `S` (`C2`) with `K` and compound `C+K` ligatures (`U1, U2, T1, T2`) with `D`; separating top-rim `S` from `K` and unfolding `C+K` ligatures defines the 11-class planar basis (`{Q, S, O, A, K, C, E, D, Y, L, N}`, where `L` comprises `-l, -r, -m` [`B2, C1, B3`] and `N` comprises `-in..-iin, -g` [`F1, G1, H1, B4`]; 47.3% dead routes).

To test whether within-class variants encode phonemic contrast, every corpus token whose stripped 11-class frame $F_{word}$ occurs with $\geq 2$ distinct within-class variants ($n = 11,099$ primary trials across `k/t`, `ch/sh`, `e/ee/eee`, `-in/-iin/-iiin` and `-l/-r`; $n = 924$ blind trials) was predicted from neighbouring words ($w_{t-1}, w_{t+1}$) via five-fold page-blocked cross-validation, reporting error reduction, held-out log-loss gain ($\Delta LL$) and block-permutation-subtracted conditional mutual information $I(\text{variant}; N_{ctx} \mid F_{word})$ (500 shuffles, where $N_{ctx}$ is the adjacent-word skeleton), benchmarked against $K = 11$-merged vowels (`a, e, i, o, u`) in fourteenth-century English medical recipes ($n = 4,763$) and Latin *Apicius* ($n = 1,363$).

### Transition sparsity, ending lockout, planar search and generative MDL

Off-diagonal sparsity counts pairs $(i, j)$ ($i \neq j$) with $< 0.05\%$ of corpus transitions across the $11 \times 11$ matrix (110 directed pairs). Word-ending lockout computes $\text{JSD}(P_{interior} \parallel P_{final})$ in bits and sums the interior mass of the five classes (`Q, K, C, E, A`) occurring at $< 1\%$ of word endings.

The 11-class planar topology comprises 19 shared chamber walls plus 5 upper-eyelid shortcut glides (`E→O`, `E→A`, `C→O`, `C→A` and `C↔Y`, while backward `*A→Y` occurs 5 times in 73,270 steps), yielding 24 core undirected links (28 including four rare eye glides). Its pure Euclidean geometry—drawn using five circles and five straight lines with no ruler or protractor (**Supplementary Fig. 1**)—illustrates fifteenth-century constructibility without claiming a surviving physical artifact. Grouping primary exits `{Y, L, N}` (3!) and eight remaining chambers (8!) yields 241,920 symmetry-reduced assignments scored exhaustively on strict walk coverage ($Z = +11.61$ across 3,628,800 10! permutations). Dictionary-free compliance on unseen validation (27 pages) and blind (22 pages) words compares single-pass 24-edge walks, two-pass `-l/-r` space splitting and full orthographic rules against length-preserving line-level character permutations ($J = TPR - FPR_{scrambled}$). Structural two-part `MDL` ($L_{spec} + L_{data|G}$ [43]) and 2,618 exit-swapped foils benchmarked the planar graph (708.7 bits on the 27 validation pages) against 19-slot unrolled (2,883.2 bits, 8.8% foil rejection), 11-slot `1D` DAG (7,465.3–8,398.5 bits, 32.8–65.9% rejection), 36/48/75-cell Cardan grille (8,398.4–12,885.8 bits) and `1D` strip (14,347.1 bits) models. Held-out probabilistic generative `MDL` ($NLL_{val} + (k / 2) \log_2 N_{train}$, fitted on the 52 discovery pages and scored on 2,569 unseen validation words) compared the 82-parameter probabilistic planar walk against dense $11 \times 11$ Markov ($k = 163$), 6-position `1D` slot ($k = 97$) and character 1-, 2- and 3-gram models ($k = 22, 281, 1,397$).

### Position-blind four-class classifier and exogenous optical coordinates

`FourClassPlanarClassifier` (`SHA-256` `5719a6c3d3484da63e739a8768cff2fdd66635e1d84ce1a37839f0e99db60a35`, frozen strictly on the 52 discovery pages) classifies every clean prose word solely from its character sequence without spatial inputs under an explicit precedence hierarchy: (1) direct legal 11-class walk terminating on `{Y, L, N, S}` with zero cross-class source collision (`Green`); (2) uniquely recoverable modification (`Blue [B]`: loop/minim reduplication, `ckh..cfh` ligature unfolding, two-pass `-l/-r` space split, uniquely removable non-canonical gallows insertion or unique-completion truncation returning $|\text{preimage}| = 1$ functional 11-class sequence); (3) multi-class ambiguous modification (`Yellow [Y]`: `p/f` plume compatible with both `K`-bearing and `K`-free discovery-set sequences, or `-m/-g` curl compatible with $\geq 2$ distinct discovery-set

`{L, N, S}` exit sequences, returning `|preimage| ≥ 2`); (4) exitless partial walk (`Red [R]`: legal prefix halting on interior `{Q, O, A, K, C, E, D}` with ≥ 2 completions within length ≤ 9); and (5) unexplained transitions or uncertain glyph readings (`Slate`).

Optical word boxes (`voynichese.com` XML alignments [47] across 51 / 52 discovery and 27 / 27 validation folios; 22,851 words) were strictly separated from classification. To eliminate bounding-box endogeneity, exogenous vertical headroom (`h_exo`, in pixels) measures clearance above the median top `y` coordinate of *non-gallows* words on the same line, and exogenous right-wall room (`r_exo`, evaluated for non-initial line words) measures horizontal clearance from the *preceding* word's right edge (`x_{i−1} + w_{i−1}`) to the folio's 95th-percentile right wall. Unpainted iron-gall quill distance was computed via Euclidean distance transform after masking all word boxes (`+6 px`) and filtering pigment washes (`max(R,G,B) − min(R,G,B) < 38`, luminance < 138) across 7 illustrated scans (`f75r, f78r, f84v, f26r, f33v, f46v, f94r`; 1,131 boxes).

### Boundary decompositions, contextual equivalence and competing models

Order-independent unique conditional slot entropies `H(S_i | S_{−i}) = H(S_1, S_2, S_3, S_4) − H(S_{−i})` decompose raw word entropy `H(W)` across opener (0.80 bits), tall `K` (0.74 bits), 1-character core (3.07 bits) and exit (1.88 bits). Within-stem conversion versus stem selection applies Kitagawa–Oaxaca decomposition [48, 49] and stem-stratified `CMH` odds ratios [50]. Masked-ending contextual recovery was evaluated via nested five-fold line- and page-blocked Laplace interpolation and via a from-scratch `L2`-regularized multinomial logistic classifier (`scipy` `L−BFGS−B`, `C ∈ {0.1, 0.3, 1.0, 3.0}`, zero pretraining) using `{L2, L1, R1, R2}` words, 2-character affixes and line-boundary indicators, tested by one-sided `α = 0.05` `TOST` 90% CI upper bounds [51] (on the 27 validation pages for `stem ≥ 3, n = 475`: +1.68 percentage points, `TOST < 3.95` percentage points; positive control *Apicius* `stem ≥ 3, n = 418`: +10.53 percentage points; sparse fourteenth-century English `stem ≥ 4` 80/20 holdout `n = 54` is underpowered at -1.85 percentage points, 95% CI `[−15.38, +10.42]`, versus +19.0% five-fold Laplace recovery across `n = 547` trials).

In **Table 1**, all six corpora (7,669–22,996 words) were evaluated through the identical `EVA`-formatted ten-metric pipeline, including Greshko's six-table homophonic *Naibbe* cipher (`α = 20`, `5:2:2:2:1:1` deck weights encrypting Pliny's *Naturalis Historia* [22]), Timm and Schinner's published self-citation generator output (`generated_text.txt`, 1,200 lines, 10,832 tokens, native 29-line pages, `seed = 19`, `canFollow = curveline`, `error_rate = 0`, `sourceChooser = page`, `morph = slim`, `suggestions = top` at 40%, `use_word_final_substitutions = true` [20]), positional-allograph *Apicius* with line-end curl `~`, a rank-matched legal planar recipe cipher, and a 20% sparse steganographic payload (`every fifth word`) inside 80% independent planar walks. Held-out sequence entropy rates used interpolated Kneser–Ney bigram smoothing (`d = 0.75`) [52] fitted on the 52 discovery pages and evaluated on the 27 validation pages.

### Within-page permutation mutual information and dilution power

Every word-boundary mutual information estimate (11-class, 1-character, 2-character and top-100 word) subtracts the empirical mean of 400 (2,000 in high-resolution verification) within-page, within-boundary-type permutations shuffling destination tokens strictly among matching unbroken-line or line-break pairs on the same folio (`ΔI = I_obs − μ_null`, $Z = (I_obs − μ_null) / σ_null$), stratified by each Davis hand [7]. Same-marginal Monte Carlo signal-injection power curves (50 trials per level `λ ∈ {0..80}%` at `α = 0.01`, `N = 2,000` breaks) mix coupled adjacent boundary pairs with independently permuted same-marginal pairs ($MDE_{80}$ = 34.4% Voynich, 52.0% English), alongside an analytic two-class Fisher benchmark matching the 27-page validation masked-ending sample size (`N = 480`, $MDE_{80}$ = 18.5%).

### Statistics and reproducibility

Hypothesis tests are two-sided (`scipy.stats` Mann–Whitney `U`, Wilcoxon signed-rank, Fisher exact, `CMH` [50] and permutation `Z`), except directional `B = 10,000` zone-enrichment permutation tests ($P \le 1.0 \times 10^{-4}$) and one-sided `α = 0.05` `TOST` upper-bound equivalence tests [51] explicitly noted as such. Clustering within physical gatherings is quantified via 5,000-iteration folio-cluster bootstraps and 2,000-iteration quire-clustered bootstraps across all 11 open-corpus Beinecke quires (`D, E, F, G, H, M, N, O, Q, S, T`). Across all 10 primary positive confirmatory tests in **Extended Data Table 1**, step-down Holm–Bonferroni [53] and Benjamini–Hochberg [54] false discovery rate corrections confirm all 10 / 10 remain significant (all $P_Holm \le 1.0 \times 10^{-4}$; $P_Holm \le 2.28 \times 10^{-6}$ across the nine exact/parametric tests). All analyses execute deterministically in Python (`v3.12`) without stochastic neural training.

### AI-assisted research and accountability

This study was conducted as an AI-assisted empirical investigation and would not have been practical at this breadth without frontier large language models (Google DeepMind Gemini 4 Carbon and Neon), which enabled iterative hypothesis testing, palaeographic and historical corpus synthesis, deterministic Python implementation and adversarial falsification. No generative AI altered manuscript images, and every reported number, test and figure is produced by deterministic, author-verified scripts; the author takes full responsibility for all data, code and conclusions.

## Methods references

## Data availability

Voynich manuscript transliterations (`RF1b.txt` `STA1` v1.03, `LSI_ivtff_0d.txt` and `GC2a-n.txt` `v101`) are publicly available via René Zandbergen (`https://www.voynich.nu/transcr.html` and `https://www.voynich.nu/extra/sta.html`) [11, 12], and high-resolution digital scans of Beinecke MS 408 (including 2014 Lazarus Project multispectral imaging) are openly available from Yale University Beinecke Rare Book and Manuscript Library (`https://collections.library.yale.edu/catalog/2002046`) [6]. Reference image `Wellcome MS 5262, f. 27r` is available from Wellcome Collection under CC BY 4.0 (`https://wellcomecollection.org/works/vr539bgv`) [44]. External historical corpora are publicly archived on Zenodo and institutional repositories: CATMuS/HTRomance Medieval Latin (`10.5281/zenodo.8288817`), French (`10.5281/zenodo.14717418`), Spanish (`v0.0.7`, `10.5281/zenodo.8406145`) and Italian (`10.5281/zenodo.14718897`) [23, 38]; Nuremberg Letterbooks (`10.5281/zenodo.13881575`) [39]; Stavronikita Greek (`10.5281/zenodo.5578251`) [46]; *Sofer Mahir* Hebrew (10.1145/3476887.3476896) [40]; Corpus of Middle English (`CME00012`, `https://quod.lib.umich.edu/c/cme/`) [35, 36]; Universal Dependencies `v2.17` (`https://universaldependencies.org/`) [41]; *The Latin Library* (`https://www.thelatinlibrary.com/`) [37]; and HisCat Catalan (`10.5281/zenodo.5615759`) [42]. Complete JSON/JSONL audit ledgers for the 79 open pages and aggregate 22 blind pages are included in `reports/experiments/` and `publication/` (0 / 125 unopened holdout pages stored or accessed).

## Code availability

All deterministic Python (`v3.12`) analysis, hardening, figure-rendering and PDF-building scripts (`publication/scripts/`, `scripts/render_codex_figures.py` and `scripts/build_codex_pdf.py`), locked partition manifests (`publication/manifests/blind_test_access_log_v1.yaml` and `sealed_unopened_125_exact_v1.yaml`), SHA-256 data-integrity checks (`publication/scripts/run_open_reproduction.py --check-data`) and automated compliance test suites (`tests/test_codex_article_compliance.py` and `tests/test_defensive_unseen_folio_parsing.py`) are included in the repository and frozen standalone `publication/` reproduction bundle (`kummervold_voynich_reproduction_bundle.zip` `SHA-256` `97f22d3e89e8fffd73cea8f8d06db9ffccd1a18c54e88883985fb2435b0cb4f7`; AES-256 encrypted peer-review archive `kummervold_voynich_reproduction_bundle.zip.enc` `SHA-256` `510f8d22b6231611090f9f75a7ab3eaa28de157cbcbd7a8109480644ff6507cf`, decryption passphrase provided confidentially to editors and referees during peer review and released publicly upon publication; **Supplementary Note 4**).

## Acknowledgements

I thank Øystein Myrland and Phoebe Parsons for critical scholarly feedback and discussion throughout this investigation. I also gratefully acknowledge Yale University Beinecke Rare Book and Manuscript Library, The Lazarus Project, and The Chester F. Carlson Center for Imaging Science at Rochester Institute of Technology (multispectral imaging reprocessed by R. Easton and released by L. F. Davis) for open manuscript imaging; R. Zandbergen for curating the `IVTFF` and `STA1` (`RF1b`) archives; the original transcribers T. Takahashi (`H`), W. F. Friedman's First Study Group (`F`, digitized by J. Reeds, J. Gillogly and J. Guy), P. Currier (`C`), J. Grove (`V`), J. Stolfi (`U`), G. Landini, J. Guy and G. Claston (`v101`); the Voynichese Project (`voynichese.com`) for open optical word-box alignments [47]; and Wellcome Collection together with the CATMuS/HTRomance, Nuremberg Letterbooks, Stavronikita, *Sofer Mahir*, *Corpus of Middle English*, HisCat, *The Latin Library* and Universal Dependencies teams for open historical corpora.

## Author contributions

P.E.K. conceived the study, designed the single-codex partition and falsification architecture, directed and audited all computational, palaeographic and statistical analyses, verified all primary sources and figures, and wrote and approved the manuscript.

## Competing interests

The author declares no competing interests.

## Additional information

**Supplementary information** The online version contains supplementary material (`Supplementary Figs. 1–5`, `Supplementary Notes 1–4` and `Supplementary Tables 1–5`) available in the accompanying Supplementary Information file.

**Correspondence and requests for materials** should be addressed to Per E. Kummervold.

# Extended Data

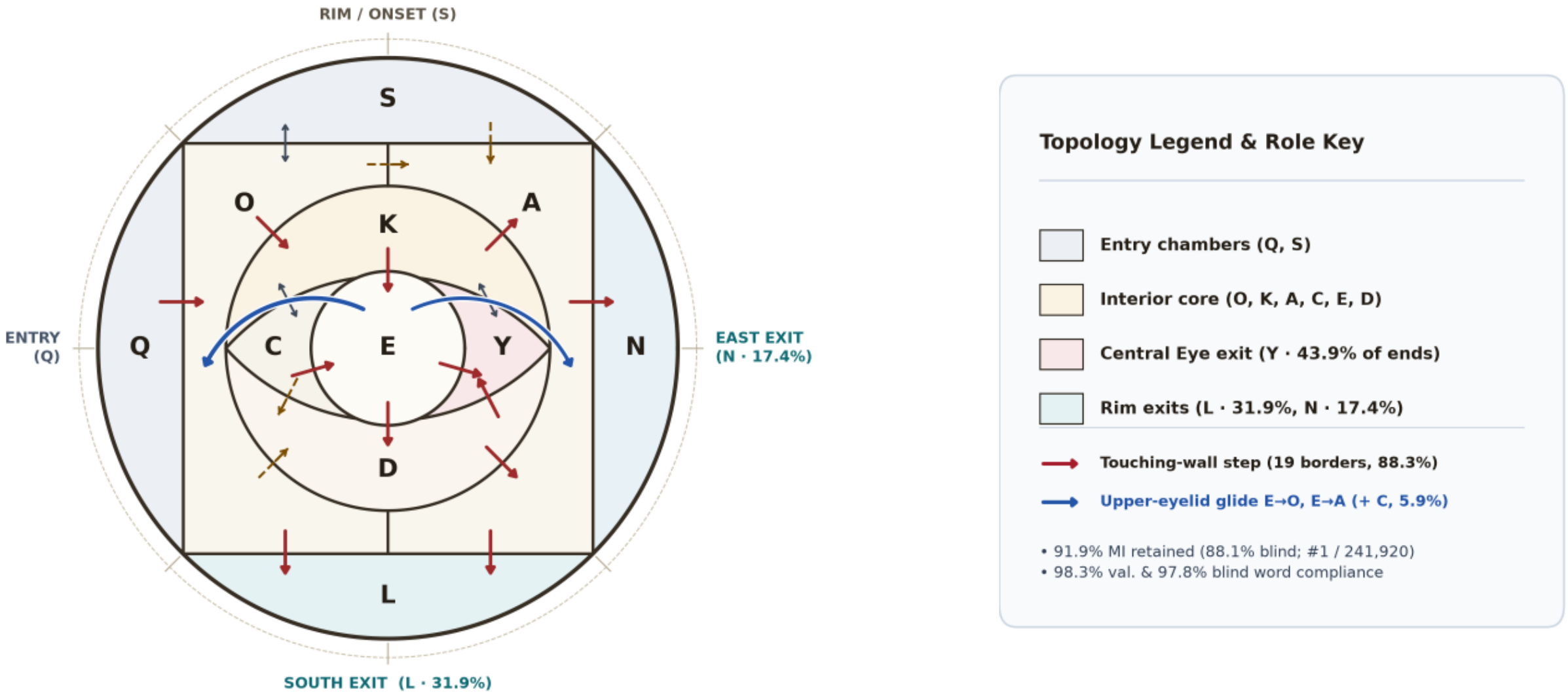

**FOUR-TIER ALPHABET CROSSWALK ACROSS THE ELEVEN FUNCTIONAL CLASSES**

| 1. Functional Class | Q<br>Entry | S<br>Rim | O<br>Bridge | K<br>Brow | C<br>Bench | E<br>Iris | D<br>Lid | A<br>Bridge | Y<br>Exit | L<br>Exit | N<br>Exit |
| --- | --- | --- | --- | --- | --- | --- | --- | --- | --- | --- | --- |
| **2. Medieval Glyph Shapes** | 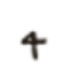 | 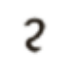 | 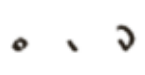 | 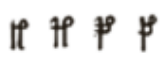 | 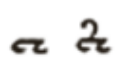 |  | 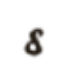 |  |  | 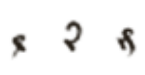 |  |
| **3. Whole-Stroke STA1 Codes** | D1 | C2 | A1, E1–2 | Q1–2, P1–2 | K1, L1, U1–2 | J1, K2 | B1, Ba | A3, Aa | A2, Ab | B2, C1, B3 | F1, G1, H1, B4 |
| **4. Archival Romanized EVA** | *q* | *s* | *o, i, ii* | *k, t, p, f* | *ch, sh (+ckh)* | *e, ee, eee* | *d* | *a* | *-y* | *-l, -r, -m* | *-in, -iin, -iiin, -g* |

**Extended Data Fig. 1 | Canonical 11-class planar reference topology and four-tier alphabet crosswalk.** Top, uniform-stroke Euclidean reference diagram (`{Q, S, O, K, C, E, D, A, Y, L, N}`) showing colour-coded chamber roles, all 19 touching-wall transitions (88.3% of steps) and the upper-eyelid shortcut glides `E→O` and `E→A` (`+ C` shortcuts, 5.9% of steps; #1 / 241,920 planar rank, 98.3% validation compliance). Bottom, four-tier crosswalk aligning each functional class (1) with its authentic medieval glyph shapes (2), whole-stroke `STA1` codes (3, including `F1, G1, H1, B4` for class `N`) and archival Romanized `EVA` equivalents (4).

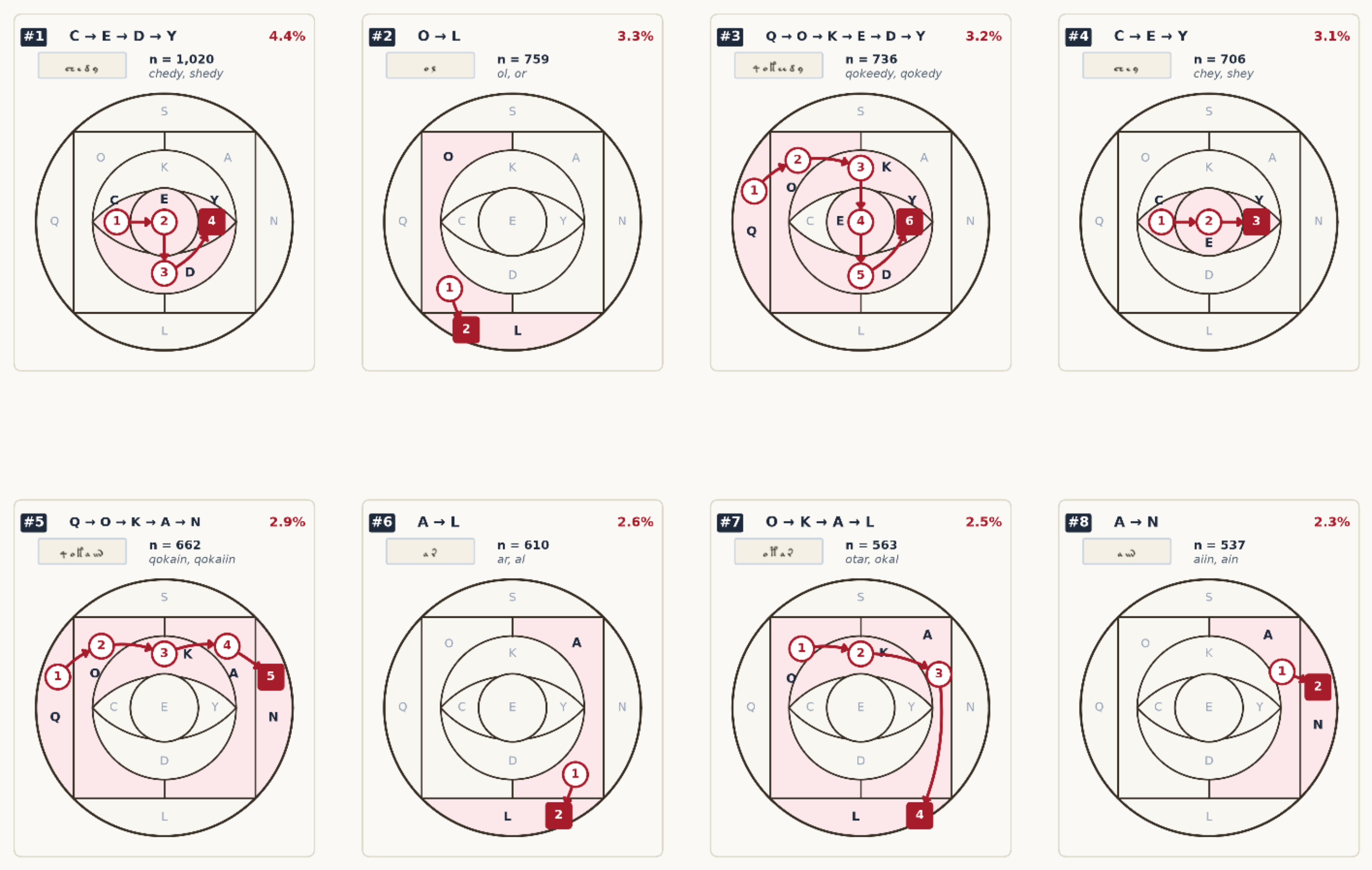

**Extended Data Fig. 2 | The eight most frequent 11-class words in the primary corpus (24.3% of all prose) traced on the planar diagram.** Unselected rank #1 through #8 functional-class words across the 79 open pages (5,593 / 22,996 prose tokens: `#1 C→E→D→Y`, 4.4%; `#2 O→L`, 3.3%; `#3 Q→O→K→E→D→Y`, 3.2%; `#4 C→E→Y`, 3.1%; `#5 Q→O→K→A→N`, 2.9%; `#6 A→L`, 2.6%; `#7 O→K→A→L`, 2.5%; `#8 A→N`, 2.3%). Every top word is a direct, minimal touching-wall path ending immediately upon reaching an exit gate (`Y`, `L` or `N`, filled square), shown alongside authentic Voynich manuscript glyph chips and archival Romanized spellings.

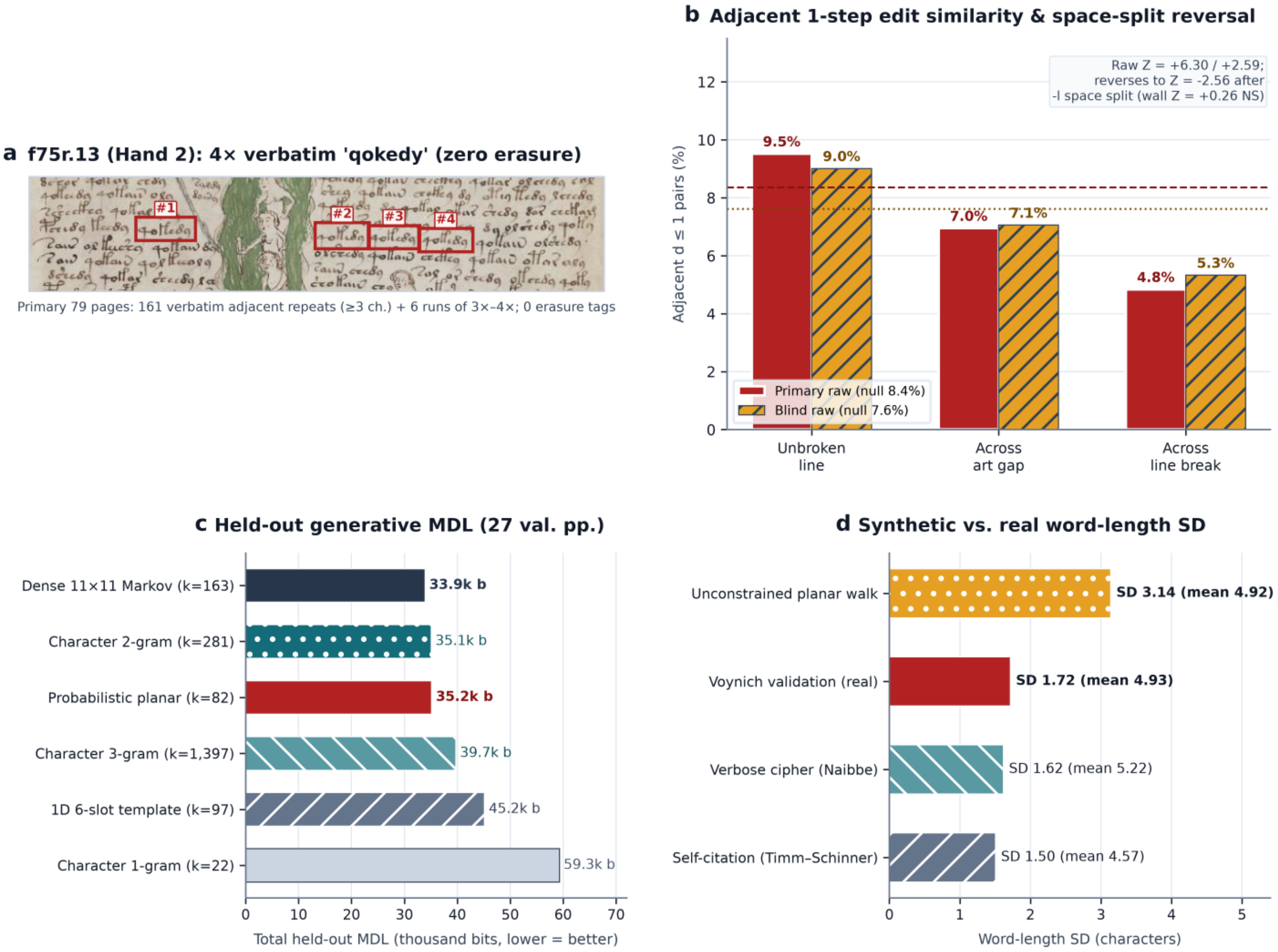

**Extended Data Fig. 3 | Uncorrected verbatim repetition (`f75r.13`), adjacent edit-distance reversal, held-out generative `MDL` and word-length dispersion.** **a**, Isotropic manuscript detail from `f75r.13` (Hand 2) boxing four consecutive verbatim `qokedy` tokens (#1–#4) written across an anatomical illustration gap with zero scribal erasure (161 immediate verbatim repeats of length ≥ 3 and 6 runs of 3×–4× across 79 open pages; 0 deletion marks). **b**, Adjacent raw 1-step edit similarity (`d ≤ 1`) inside unbroken lines (9.5% primary, $Z = +6.30$; 9.0% blind, $Z = +2.59$), across illustration gaps (7.0%, 7.1%) and across line breaks (4.8%, 5.3%), reversing to $Z = -2.56$ once `-l` space fusions are split (1-step wall-hop $Z = +0.26$ NS). **c**, Total held-out probabilistic `MDL` (thousand bits; fitted on 52 discovery pages, scored on 2,569 unseen validation words) comparing dense 11 × 11 Markov (`33.9k`, `k = 163`), character 2-gram (`35.1k`, `k = 281`), probabilistic 11-class planar walk (`35.2k`, `k = 82`), character 3-gram (`39.7k`, `k = 1,397`), 6-position `1D` slot template (`45.2k`, `k = 97`) and character 1-gram (`59.3k`, `k = 22`). **d**, Observed versus synthetic word-length standard deviation (mean length in parentheses, including *Naibbe* `mean 5.22, SD 1.62`), highlighting unconstrained planar-walk length overdispersion (`SD 3.14` versus 1.72 observed).

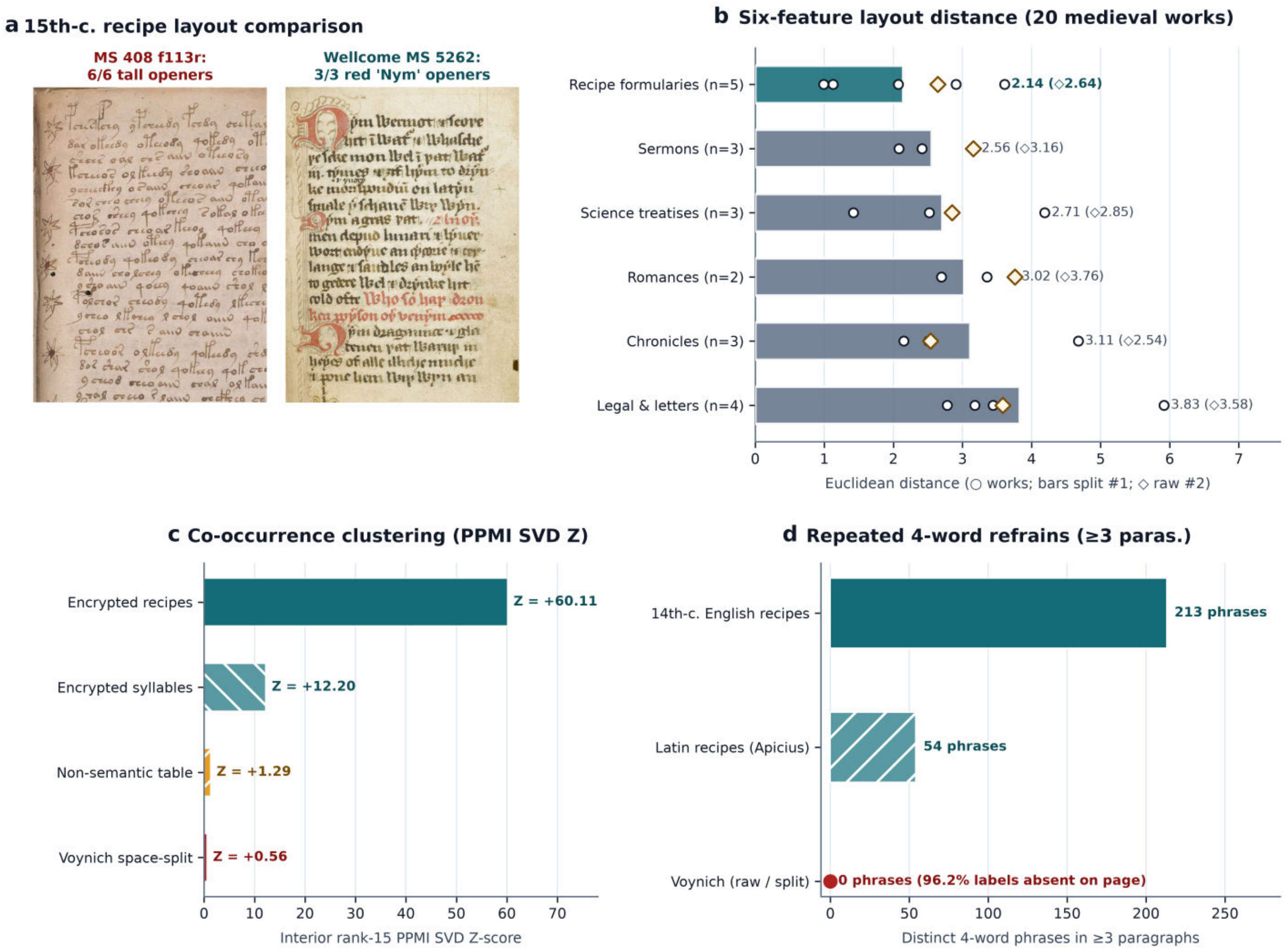

**Extended Data Fig. 4 | Fifteenth-century recipe formulary layout comparison and interior lexical co-occurrence controls.** **a**, Isotropic (`1:1`) visual comparison between Beinecke MS 408 starred recipe folio `f113r` (6 / 6 tall gallows paragraph openers; 93.6% overall) and contemporary Middle English medical receipt book `Wellcome MS 5262, f. 27r` (3 / 3 rubricated *Nym* [`Take`] openers, c. 1400–1425, CC BY 4.0 [44]). **b**, Six-feature standardized Euclidean layout distance across 20 medieval works (`○`) in six genres, comparing space-split (2.14, rank #1) and raw (2.64, rank #2 behind Chronicles 2.54) Voynich text. **c**, Interior rank-15 truncated `PPMI SVD` singular-value concentration `Z`-scores comparing Voynich ($Z = +0.56$) and a non-semantic lookup table (+1.29) against table-encrypted Middle English syllables (+12.20) and taxonomic recipes (+60.11). **d**, Count of distinct four-word procedural phrases repeated across ≥ 3 paragraphs in Voynich (0, despite 1.51× local within-paragraph single-word echoing, $Z = +6.79$), Latin *Apicius* (54) and fourteenth-century English recipes (213).

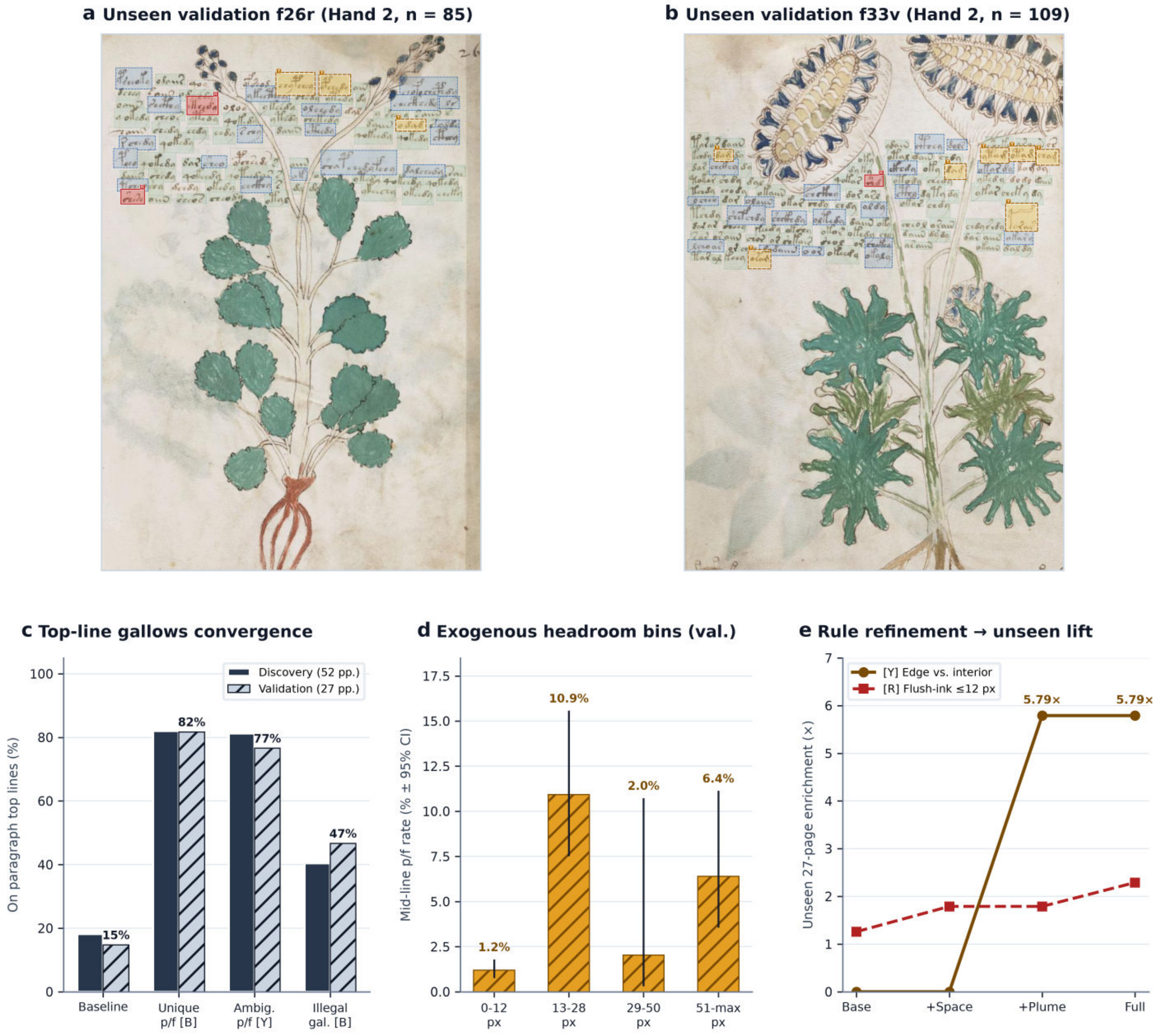

**Extended Data Fig. 5 | Additional unseen validation herbal folia (`f26r`, `f33v`), illegal-gallows convergence and exogenous headroom bins.** **a, b**, Full-page position-blind four-class overlays evaluated out-of-sample with zero rule retuning on unseen 27-page validation herbal folia `f26r` (Hand 2, `n = 85` words, **a**) and `f33v` (Hand 2, `n = 109` words, **b**). **c**, Percentage of tokens occurring on paragraph top lines across 52 discovery and 27 unseen validation pages, showing non-canonical removable gallows insertions (46.7% validation `[n = 15]`, 3.17× over 14.7% baseline, $P = 0.0034$) sharing the top-line habitat of surface-legal unique (81.7%) and ambiguous (76.6%) `p/f` plumes. **d**, Out-of-sample 27-page validation mid-line `p/f` rate (± 95% Wilson CI) across exogenous non-gallows baseline headroom bins (0–12, 13–28, 29–50 and `51–max px`), showing the non-monotonic sub-paragraph peak at `13–28 px` (10.9%) and elevated > 50 px rate (6.4%) relative to tight `0–12 px` interior lines (1.2%). **e**, Out-of-sample 27-page validation enrichment ratios across progressive discovery-set rule refinement (`Base → +Space → +Plume → Full`) for `[Y]` edge collisions (0.00× → 5.79×) and `[R]` flush-ink (≤ 12 px) stubs (1.26× → 2.29×).

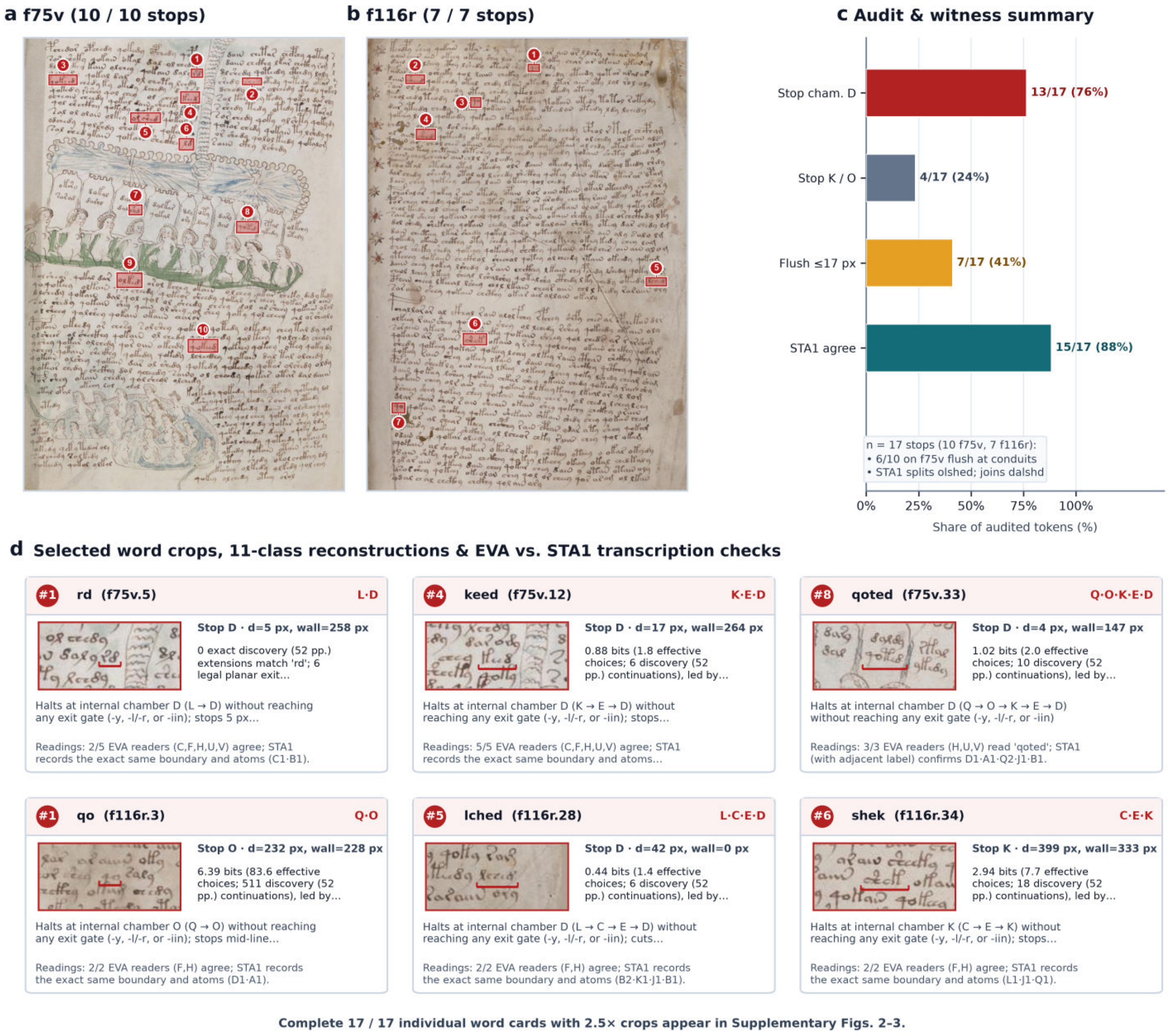

**Extended Data Fig. 6 | Audited exitless partial walks on discovery folia `f75v` (10 / 10) and `f116r` (7 / 7). a, b**, Full-page position-blind maps locating all 10 / 10 exitless stops on `f75v` (**a**, Hand 2) and 7 / 7 stops on `f116r` (**b**, Hand 3). **c**, Summary across all 17 stops: chamber distribution (13 `D`, 3 `O`, 1 `K`), flush conduit/wall proximity (7 / 17, 6 / 10 on `f75v`) and `EVA`/`STA1` boundary agreement (15 / 17). **d**, Six representative 2.5× ink crops (`#1 rd`, `#4 keed ↔ sol`, `#8 qoted`, `#1 qo`, `#5 lched`, `#6 shek`) with conditional continuation entropy (`H`, `2^H`) and `STA1` alignment. Complete 17 / 17 individual word cards appear in **Supplementary Figs. 2–3**.

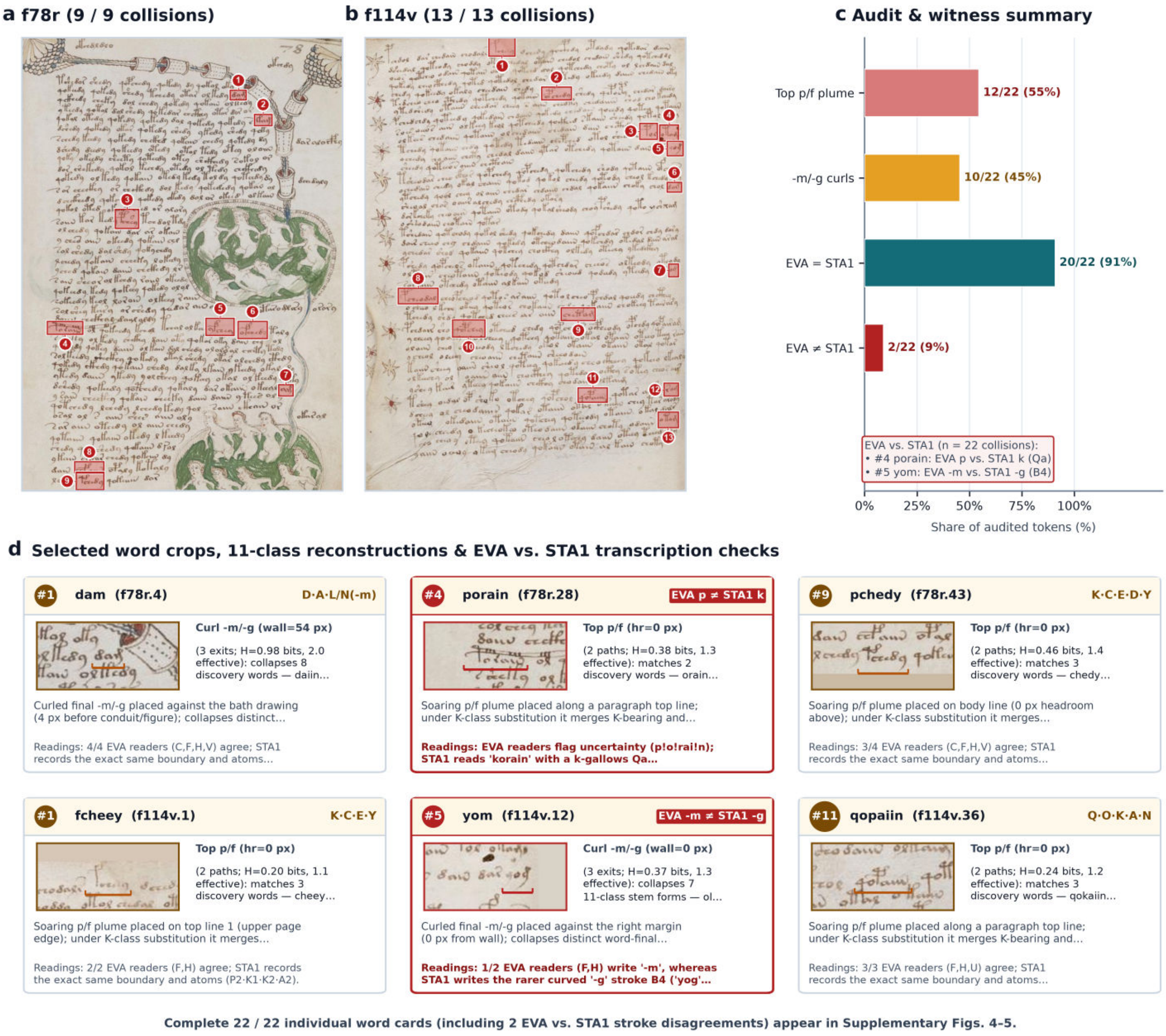

**Extended Data Fig. 7 | Audited multi-class ambiguous collisions on discovery folia `f78r` (9 / 9) and `f114v` (13 / 13).** **a, b**, Full-page position-blind maps locating all 9 / 9 collisions on `f78r` (**a**, Hand 2) and 13 / 13 collisions on `f114v` (**b**, Hand 3). **c**, Summary across all 22 tokens (12 top-headroom `p/f` plumes, 10 right-margin `-m/-g` curls; 20 / 22 `EVA`–`STA1` stroke-class agreement) flagging two class-level disagreements (`#4 porain`: `EVA p` vs `STA1 k`; `#5 yom`: `EVA -m` vs `STA1 -g`). **d**, Six representative 2.5× crops highlighting same-folio sibling stems (`pchedy`, `qopaiin`) and both `EVA≠STA1` witnesses. Complete 22 / 22 individual word cards appear in **Supplementary Figs. 4–5**.

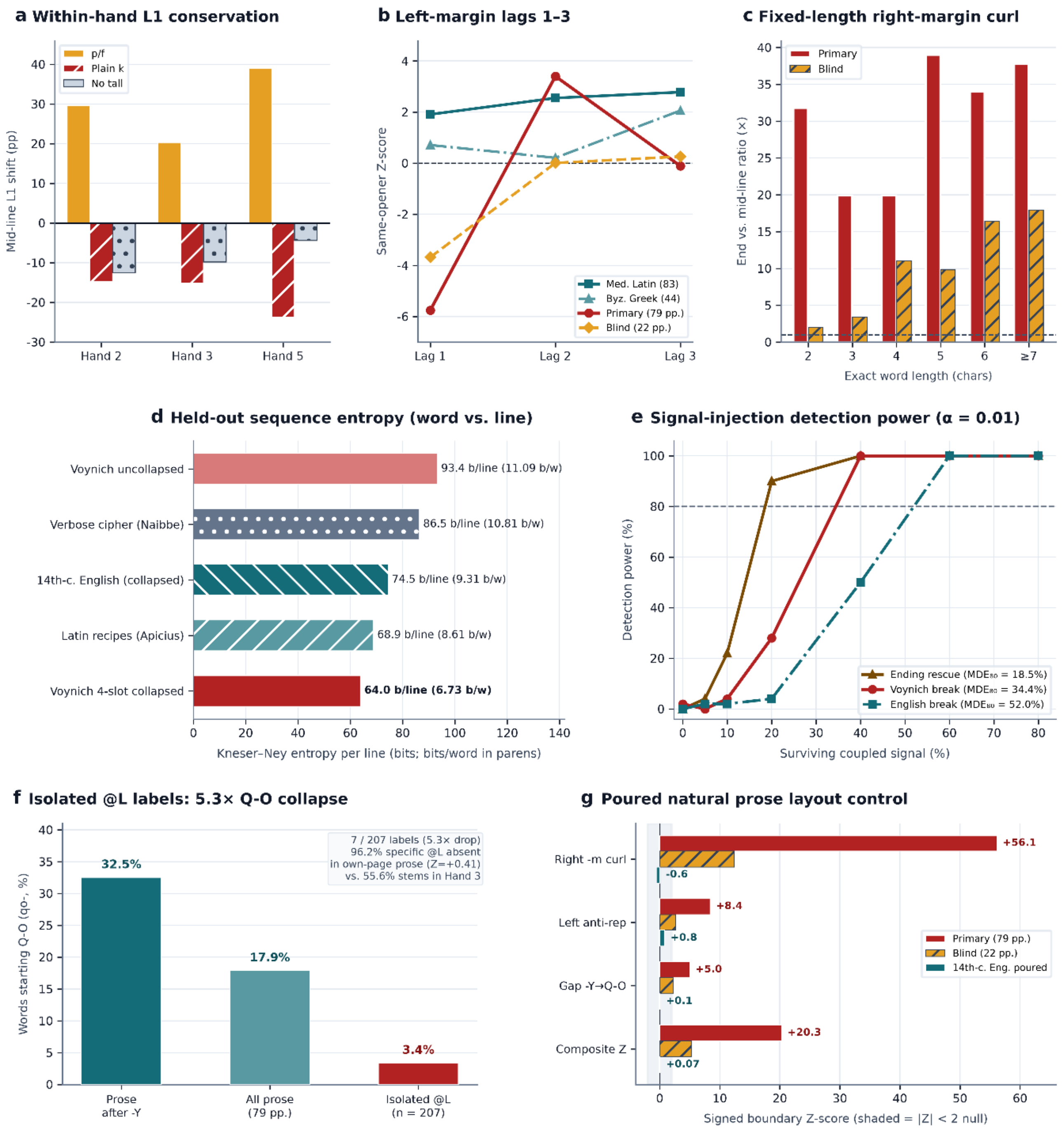

**Extended Data Fig. 8 | Confound-elimination controls, sequence entropy, power curves, standalone labels and poured natural prose.** **a**, Zero-sum page-top Line 1 mid-line shifts (percentage points, `Word 1` excluded) computed strictly within individual scribes (`Hand 2`, `Hand 3`, `Hand 5`), showing `p/f` gains matched by losses in both plain `k` and gallows-free words in every hand. **b**, Vertical left-margin opener repetition `Z`-scores across `Lag 1–3` comparing primary (-5.75 → +3.40 → -0.11) and blind (-3.68 → +0.01 → +0.26) Voynich pages against 7-binned Medieval Latin (83 MSS) and Byzantine Greek (44 folios). **c**, Wrapped right-margin `–m/–g` ratios stratified by exact length (2 to ≥ 7 chars) across primary (19.9×–39.0×) and blind (2.0×–17.9×) pages. **d**, Held-out Kneser–Ney entropy per line (64.0 bits/line `[6.73 b/w]` four-slot Voynich versus 68.9 Latin, 74.5 English, 86.5 *Naibbe*, 93.4 uncollapsed Voynich). **e**, Signal-injection detection power ($\alpha = 0.01$) comparing masked-ending rescue ($MDE_{80}$ = 18.5%) and line-break dilutions (34.4% Voynich, 52.0% English). **f**, Standalone `@L` diagram/plant labels ($n = 207$) showing 5.3× `Q–O` (`qo–`) collapse (3.4% vs 17.9% prose and 32.5% after `–Y`; 96.2% specific `@L` absent on own page, Z = +0.41, vs 55.6% stems in Hand 3). **g**, Layout-pouring negative control pouring fourteenth-century English medical recipes onto exact Voynich line and gap widths (composite Z = +0.07 vs +20.3 primary and +5.3 blind).

### Extended Data Table 1 | Summary of primary confirmatory hypothesis tests, quire-clustered uncertainty and step-down multiple-testing corrections

| Evidential stream & primary confirmatory test | Primary (79 open / 27 val. pp.) | Blind (22 pp.) / Benchmark | Raw `P` | Step-down `P_Holm` (`BH q`) |
| --- | --- | --- | --- | --- |
| **1. Sign compression:** Five-reader within-class palaeographic dispute enrichment | 55.3% (1,195 / 2,161 across 26,716 pairs), 20.6× over 2.7% | Within-class rescue -0.03% (+0.69% blind) vs +19.1% English | $< 1.0 \times 10^{-300}$ | $< 1.0 \times 10^{-299}$ ($< 5.0 \times 10^{-300}$) |
| **2. Planar grammar:** Symmetry-reduced 241,920 ranking & unseen compliance | Rank #1 (Z = +11.61); 98.3% recurring (J = +71.6%) | 97.8% blind recurring (J = +68.5%); 95.0% raw step coverage | $3.6 \times 10^{-31}$ *(Z)* | $2.88 \times 10^{-30}$ ($1.20 \times 10^{-30}$) |
| **3. Five-scribe dial:** Page-level Currier A (`H1`) vs B (`H2–3`) leftward exit `→ O` | 50.0% vs 15.5% (15 vs 73 pp., 101 pooled) | Out-of-sample 22 blind pp. (13 vs 4 pp.): $P = 8.40 \times 10^{-4}$; H4 40.2% | $2.22 \times 10^{-9}$ | $6.66 \times 10^{-9}$ ($2.78 \times 10^{-9}$) |
| **4. Position-blind maps:** Unseen 27-page `[Y]` edge vs quiet interior (`CMH OR`) | 9.47% vs 1.63% (OR = 5.86; `L1 9.59`, `RM 11.77`, `w0 16.93`) | Exogenous headroom >40 vs ≤20 px: 4.19× ($P = 1.26 \times 10^{-4}$) | $\leq 1.0 \times 10^{-4}$ *(perm.)* | $\leq 1.0 \times 10^{-4}$ ($\leq 1.0 \times 10^{-4}$) |
| **5. Exogenous right wall:** Preceding-word room ≤ 90 px vs > 160 px (27 val. pp.) | 15.81% vs 1.00% (15.87× unseen; 23.48× discovery) | `0–12 px` unpainted quill `[R]` stubs 3.80% (2.29×) | $1.38 \times 10^{-26}$ | $9.66 \times 10^{-26}$ ($3.45 \times 10^{-26}$) |
| **6. Top-edge Slot 2:** Page-top `L1` mid-line `p/f` surge (`Word 1` excluded) | +26.0 pp `L1` (57/68 pp.; all-para-top +16.6 pp, quire CI `[+14.9, +25.5]`) | +19.4 pp blind (P = 0.0020); 83.2% within-stem (OR = 29.7) | $1.31 \times 10^{-11}$ | $5.24 \times 10^{-11}$ ($1.87 \times 10^{-11}$) |
| **7. Right-edge Slot 4:** Wrapped `−m/−g` surge & `TOST` context equivalence | 38.5× (75/79 pp.; quire CI `[18.5×, 51.8×]`; 96.0% within-stem) | 12.1× blind ($P = 3.26 \times 10^{-4}$); Latin 0.97×; TOST < 3.95 pp | $3.75 \times 10^{-14}$ | $2.25 \times 10^{-13}$ ($7.50 \times 10^{-14}$) |
| **8. Left-edge Slot 1:** Vertical opener anti-duplication & `qo− → ch/sh−` swap | Z = -6.86 (0 / 198 books); qo- -13.4 pp, ch/sh- +17.4 pp | Blind Z = -2.33 (0.0% `qo−` repeats); `Lag 1–2` -5.75 → +3.40 | $6.89 \times 10^{-12}$ *(Z)* | $3.45 \times 10^{-11}$ ($1.15 \times 10^{-11}$) |
| **9. Illustration outlines Slot 3:** Unjoined pre-gap stubs (`+` post-gap ≤ 3-char surge) | 16 / 18 (88.9%) non-exit (29 / 33 incl. 1-ch `s`; post-gap 2.08×, $P=4.26\times10^{-8}$) | Blind post-gap 2.01× ($P = 8.09 \times 10^{-4}$); pre-gap `−m` P = 0.32 NS | $1.14 \times 10^{-6}$ | $2.28 \times 10^{-6}$ ($1.27 \times 10^{-6}$) |
| **10. Within-line carryover & break reset:** Within-line boundary `MI` *(vs break null)* | Within-line Z = +343.6 *(within shuffle null at wraps: Z = +0.07, P = 0.443)* | Blind Z = +28.3 *(break Z = +0.37)*; Latin +17.6, Greek +9.0 | $< 1.0 \times 10^{-300}$ *(Z)* | $< 1.0 \times 10^{-299}$ ($< 5.0 \times 10^{-300}$) |

*Note: Exact/parametric two-sided tests (Rows 1 $\chi^2$, 3 Mann–Whitney `U`, 5–7 `CMH`/Wilcoxon, 9 binomial) are distinguished from two-sided Gaussian-approximation `P`-values extrapolated from permutation `Z`-scores (`(Z)`, Rows 2, 8, 10) and the empirical `B = 10,000` permutation-rank floor (`(perm.)`, Row 4).*

### Extended Data Table 2 | Forensic profile across all five Davis scribal hands (`STA1` `RF1b`; +1 unassigned folio `f115r`, 461 words)

| Scribe (Currier dialect) | Pages (`Open + Blind`) | Words (`Open + Blind`) | Planar compliance (`%`) | Leftward exit `→ O` (`%`) | Top-line `p/f` shift | Wrapped right-end `−m/−g` | Boundary `MI Z` (`Line → Break`) | `−y → qo−` lift (`Line → Break`) |
| --- | --- | --- | --- | --- | --- | --- | --- | --- |
| **Hand 1** *(Currier A)* | `2 + 13` (15) | `435 + 1,551` (1,986) | 94.6 | 53.5 / 50.1 | 19.5× (+3.4 pp on 2 pp.) | 34.3× (8.8× blind, $P = 2.8 \times 10^{-13}$) | **+34.7 → +0.31** | 2.4× → 0.7× (NS) |
| **Hand 2** *(Currier B)* | `40 + 4` (44) | `9,845 + 585` (10,430) | 95.6 | 12.8 / 17.5 | +29.5 pp (29.2×) | 36.9× (13.4× blind, $P = 1.1 \times 10^{-122}$) | **+219.3 → -1.91** | 5.4× → 1.2× (NS) |
| **Hand 3** *(Starred B)* | `29 + 0` (29) | `11,410 + 0` (11,410) | 94.2 | 20.5 | +20.3 pp (18.4×) | 34.8× ($P = 3.1 \times 10^{-232}$) | **+208.1 → +1.28** | 3.8× → 1.1× (NS) |
| **Hand 4** *(Blind Astro)* | `0 + 4` (4) | `0 + 233` (233) | 92.7 | `—` / 40.2 | 3.7× (para tops) | 9.4× (P = 0.0095) | **+3.2 → -2.41** | 4.4× → 0/23 (NS) |
| **Hand 5** *(Minor B)* | `7 + 0` (7) | `845 + 0` (845) | 94.9 | 28.3 | +39.0 pp (15.6×) | 28.0× ($P = 2.1 \times 10^{-15}$) | **+10.5 → -0.71** | 3.2× → 0.7× (NS) |

*Note: Hand 1 boundary `MI` and `−y → qo−` pool all 15 Hand 1 folios (2 Open + 13 Blind) for sample adequacy (435 Open words alone), whereas Hand 2 boundary `MI` (+219.3 → -1.91) is reported strictly on 40 Open folios (4 Blind Hand 2 folios replicate within-line +10.42; 21 of 22 Blind pages contain `@P` running prose plus 1 label-only page).*

# Supplementary Information: Combinatorial grammar without lexical conservation in the Voynich codex

**Per E. Kummervold, PhD** · National Library of Norway · ORCID: 0000-0003-1007-0945

## Contents

## Supplementary Note 1 — Secondary codicological and palaeographic observations

Eight secondary observations across the 79 open pages corroborate rule-governed visual composition while carrying plausible alternative explanations if considered in isolation; they are documented here alongside the Extended Data controls:

1. **Absence of explicit scribal deletion marks despite 161 verbatim word stutters:** Across all 22,996 primary `STA1` running-prose tokens, explicit scribal strikethroughs, expunction dots or interlinear corrections are virtually absent (0 deletion tags), even across 161 immediate verbatim word repetitions of length $\geq 3$ (188 all lengths, including four consecutive `qokedy` tokens on `f75r.13` — **Extended Data Fig. 3a**) and 16 / 18 unjoined non-exit pre-gap walk stubs.
2. **Five-fold collapse of `Q–O` (`qo–`) openers on standalone diagram and plant labels:** Across 207 standalone `@L` labels on the 79 open pages, `qo–` drops 5.3-fold (3.38% versus 17.88% in running prose and 32.52% after `–Y`, Fisher $P = 2.0 \times 10^{-10}$; **Extended Data Fig. 8f**). Although bare nominal labels could exhibit reduced prefixation in isolation, pairing this drop with 96.2% own-page prose disconnect (`item 6`) supports `–Y → Q–O` operating primarily as a continuous-line motor rhythm.
3. **Folio-local top-line cadence echo without global template recycling:** On starred recipe folio `f113r`, Paragraph 2 and Paragraph 6 share top-line cadence overlap ($Z = +3.51$), whereas manuscript-wide cross-paragraph top-line template recycling across the 79 open pages is null ($Z = -0.25$), arguing against rigid mechanical copying from a single fixed grille sheet.
4. **Layout-pouring negative control on natural Middle English prose:** Pouring fourteenth-century Middle English medical recipes [35, 36] into the exact physical line lengths and illustration gap coordinates of the 79 open pages produces zero spurious boundary enrichments (composite signed $Z = +0.07$ versus Voynich +20.30 primary and +5.26 blind; **Extended Data Fig. 8g**), confirming that the boundary effects in **Figs. 4–5** do not arise from line-wrapping geometry alone.
5. **Within-paragraph lexical echoing without multi-word procedural phrases:** Exact word repetition increases 1.51-fold within paragraphs relative to cross-paragraph pairs on the same folio ($Z = +6.79$), reproducing local topical drift (compare Timm & Schinner self-citation [20]) despite 0 four-word phrases recurring across $\geq 3$ paragraphs (**Extended Data Fig. 4d**).
6. **Page-local disconnect of standalone plant/nymph labels (96.2%):** Across the 79 open pages, 96.2% of specific standalone `@L` label word types (`freq ≤ 15×`; 5 / 133 matches, $Z = +0.41$ versus $4.08 \pm 2.28$ folio-shuffled null) never appear anywhere in the running prose written on the very same page, even though stripped 11-class word stems overlap 55.6% (10 / 18 on `f89r2`) across Hand 3 (**Extended Data Fig. 8f**).
7. **Workshop production feasibility:** Producing ~38,000 five-character words across 102 surviving calfskin folios (~14–15 skins) at fluent gothic bookhand speeds (15–25 words per minute once familiar with the 11-class transitions) requires roughly 25–45 hours of pure pen-time (2–4 person-months including vellum ruling and botanical/balneological illustration).
8. **Scope exclusion of non-Voynich marginalia:** Later or peripheral Latin/Germanic-script additions (including final-verso charm-like lines, `f66r` corner annotation and Latinate Zodiac month names) lie outside the Voynich script corpus and are neither modelled nor excluded as authentic fifteenth-century annotations by this analysis.

## Supplementary Note 2 — Transparent null, attenuated and residual boundary audits

To prevent selective reporting, five null, attenuated or nuanced results encountered during adversarial stress-testing are documented explicitly:

1. **Single-sign within-line substitutions swap slot peers rather than adjacent planar walls:** Among 548 adjacent word pairs in unbroken open-set lines differing by exactly one 11-class symbol (61 in the 22 blind pages), substitutions across touching planar walls occur at 38.14% versus 37.66% marginal expectation (Z = +0.26 NS; blind Z = -0.41 NS). The commonest swaps exchange competing exit classes (`L ↔ N`, 163×) or parallel bridges (`A ↔ O`, 86×; `C ↔ K`, 42×), indicating slot-level variation rather than spatial finger-slip across chamber borders.
2. **Paragraph-final and page-bottom lines show flat `p/f` and `−m/−g` rates:** Unlike page-top Line 1 and wrapped right margins, bottom lines of paragraphs and pages show no excess `p/f` plumes (1.34% mid-body versus 1.10% paragraph-final versus 1.78% page-bottom) or `−m/−g` curls (2.81% versus 1.92% versus 2.89%).
3. **Words immediately preceding interior illustration outlines do not surge in `−m/−g`:** Pre-gap tokens show 1.12% (2 / 179) `−m/−g` versus 0.64% clean mid-line (Fisher P = 0.32 NS; blind 1.43% versus 1.55%, P = 1.0 NS), isolating `−m/−g` curl compression specifically to the outer right parchment margin while interior outlines trigger exitless `[R]` halts (3.95%) and 2.08× post-gap short restarts (**Figs. 4b, 5e**).
4. **Within-line illustration drawing gaps attenuate `−y → qo−` without significant carryover:** Across interior drawing gaps (`n = 187` pairs), `−y → qo−` drops from 32.7% (unbroken mid-line) to 9.6% (10 / 104), statistically indistinguishable from post-non-`−y` gap transitions (4.8%, 4 / 83, Fisher P = 0.27 NS).
5. **Residual 1.74% non-compliant recurring words and Currier A/B stripped-core frequency divergence:** On the 27 unseen validation pages (`n = 2,125` recurring tokens), the 37 (1.74%) non-compliant words (38 / 1,732 = 2.19% on the 22 blind pages) split evenly between 19 rare non-adjacent steps and 18 unmerged interior-class stops (`qokaldy 2×`, `ched 2×`, `qoy 1×`, `sheo 1×`, `cheod 1×`), exhibiting no secondary grammar. Similarly, although 90.5% of Hand 1 (Currier A) token mass uses stripped cores attested ≥ 2× in Hands 2–3 (Currier B), relative stripped-core frequencies still differ modestly (`JSD H1 ‖ H2 = 0.345` bits versus `H2 ‖ H3 = 0.114` bits), reflecting secondary scribe-level habit variation atop the shared 11-class topology.

---

## Supplementary Note 3 — Unified explanation of nine longstanding empirical anomalies in Voynich scholarship

| Established Voynich anomaly (prior literature) | Mechanistic origin under the 11-class planar grammar and layout-priority production |
| --- | --- |
| **1. Rigid slot word templates & low character $h_2$ (~2.0 bits)** *(Bennett 1976 [13]; Stolfi 2000 [14])* | Direct consequence of 47.3% dead transitions, 62.1% ending lockout (5 locked-out classes) and 91.3% one-way outward traversal across the 24-link planar graph (**Figs. 2a–b, 3a–c**). |
| **2. Zipfian word-frequency scaling & large apparent vocabulary** *(Landini 2001 [15]; Bowern & Lindemann 2021 [21])* | Multiplicative path probabilities across 4–6 steps (with the top 8 short touching-wall walks alone generating 24.3% of all text; **Extended Data Fig. 2**) combined with within-class calligraphic variation, `L`-exit space fusions (4.0%), physical margin overwrites (5.1%) and within-line carryover (10.5%; 15.0% deduplicated). |
| **3. Currier Languages A and B & five scribal hands** *(Currier 1976 [8]; Davis 2020 [7])* | Identical 11-class graph operated across all five hands with a single continuous routing dial (53.5% leftward `→ O` in Hand 1 down to 12.8% in Hand 2; **Fig. 3d–f**, **Extended Data Table 2**). |
| **4. Anomalous adjacent word similarity (`d ≤ 1` pairs)** *(Timm & Schinner 2020 [20])* | 68.3% driven by omitted spaces after `L` (Z = +6.30 raw reversing to Z = -2.56 after `−l` space splitting) plus within-line `−y → qo−` and `−s → a−` liaison resetting across every line break (**Extended Data Fig. 3b**, **Fig. 6**). |
| **5. Paragraph- and top-line-initial elaborate `p/f` gallows** *(Currier 1976 [8]; D'Imperio 1978 [9])* | Visual headroom ornamentation converting both `k`-bearing (-15.7 pp) and gallows-free (-10.9 pp) stems (83.2% within-stem, CMH OR = 29.7, exogenous headroom 4.19×; **Figs. 4c, 5a**). |
| **6. Line-final `−m/−g` concentration ("line-as-functional-unit")** *(Currier 1976 [8]; Timm & Schinner 2020 [20])* | Right-margin spatial compression (38.5× wrapped vs mid-line; 15.87× exogenous ≤ 90 px wall room; 96.0% within-stem, CMH OR = 47.3) receding on short paragraph ends (8.4% vs 23.5%, $P = 1.38 \times 10^{-6}$) and absent in medieval Latin `HTR` (0.97× [23, 38]; **Fig. 5b**). |
| **7. Strong word-boundary coupling (`−y → qo−`) inside lines & line-break reset** *(Currier 1976 [8]; Stolfi 2000 [14]; Timm & Schinner 2020 [20])* | Within-line motor rhythm (Z = +343.6 primary, +28.3 blind) that collapses to zero (Z = +0.07, P = 0.443) across every paragraph-internal line wrap in all five hands (**Fig. 6**). |
| **8. Section-level "keyword" clustering without repeatable phrases** *(Montemurro & Zanette 2013 [19])* | Scribal dial settings (`Hand 1` herbal A vs `Hand 2` balneological B vs `Hand 3` recipe B) and 1.51× local paragraph echo shift unigram frequencies across sections while interior `PPMI SVD` (Z = +0.56 [45]) and 4-word refrains (0) remain flat (**Extended Data Fig. 4c, d**). |
| **9. High inter-transcriber disagreement on minims, benches and gallows** *(Zandbergen & Stolfi 2025 [11])* | 55.3% of five-reader single-sign disagreements (1,195 / 2,161 across 26,716 word pairs, 20.6× chance) fall strictly inside the exact functional equivalence classes (`N, K, E, C, L`) where calligraphic variants carry zero cross-word contextual information (**Fig. 1d**). |

---

## Supplementary Note 4 — Deterministic standalone reproduction and prospective unopened-holdout protocol

Every empirical statistic, table and figure in the main article, Extended Data and Supplementary Information can be verified deterministically on macOS or Linux (`Python 3.12`) without accessing any of the 125 unopened holdout pages:

```
# 1. Verify raw archive SHA-256 digests and confirm 0 / 125 unopened holdout pages exist in frozen_unopened_125/
.venv/bin/python publication/scripts/run_open_reproduction.py --check-data
.venv/bin/python publication/scripts/run_open_reproduction.py --dry-run

# 2. Re-render all 19 codex figures (Figs. 1-6, Extended Data Figs. 1-8, Supplementary Figs. 1-5) and lossless PDFs
MPLCONFIGDIR=/tmp/mpl_voynich PYTHONPATH=src:scripts .venv/bin/python scripts/render_codex_figures.py
.venv/bin/python scripts/build_codex_pdf.py

# 3. Execute automated structural, reference, numeric parity and holdout-protection test suites
.venv/bin/pytest -q tests/test_codex_article_compliance.py tests/test_defensive_unseen_folio_parsing.py
```

**Prospective validation protocol for independent evaluation on the 125 unopened pages (55.3%):** Without modifying a single parameter or code line (`FourClassPlanarClassifier` `SHA-256` `5719a6c3d3484da63e739a8768cff2fdd66635e1d84ce1a37839f0e99db60a35`; frozen standalone reproduction archive `kummervold_voynich_reproduction_bundle.zip` `SHA-256` `97f22d3e89e8fffd73cea8f8d06db9ffccd1a18c54e88883985fb2435b0cb4f7`; AES-256 encrypted peer-review archive `kummervold_voynich_reproduction_bundle.zip.enc` `SHA-256` `510f8d22b6231611090f9f75a7ab3eaa28de157cbcbd7a8109480644ff6507cf`, decrypted via `openssl enc -d -aes-256-cbc -pbkdf2 -iter 600000 -in kummervold_voynich_reproduction_bundle.zip.enc -out kummervold_voynich_reproduction_bundle.zip`), independent reviewers may supply the 125 reserved `IVTFF` folio IDs (`SHA-256` `887f05d89b280ad94684ff3ed38f4528fc43a4f9a0d761cf9de2c55cf93a1fd2`) to test five locked prospective predictions: (1) frozen `K = 11` bigram mutual information retention $\geq 85\%$; (2) dictionary-free recurring-word 24-link planar compliance $\geq 95\%$ ($> 60$ percentage points above line-scrambled controls); (3) position-blind `[Y]` boundary odds ratio $\geq 4.0$ across top/right/opener edges versus quiet line interiors; (4) wrapped right-margin `-m/-g` enrichment $\geq 8.0\times$ with masked-ending contextual rescue $< 5$ percentage points; and (5) within-line 11-class boundary mutual information $Z > +15$ collapsing to `|Z| < 2.5` across paragraph-internal line breaks within each scribal hand.

---

## Supplementary Table 1 — Locked 226-page codex partition, chronological governance and denominator reconciliation

| Partition stratum | Pages (`%` of 226) | Word counts (`STA1` / `EVA` clean / boxed) | Chronological role & access status | Named folios cited in main text, figures or SI |
|---|---|---|---|---|
| **Discovery (52 pages)** | 52 (23.0%) | 20,507 `EVA` (20,490 clean; 20,282 boxed on 51 scans; $\geq 0.75$ length quantile) | Unsupervised clustering, planar graph, 4-class rule freeze (`SHA-256`), generative `MDL` & logistic fit | `f57r, f66r, f75r, f75v, f78r, f84v, f89r2, f103r, f111r, f113r, f114r, f114v, f115r, f116r` *(100% within discovery)* |
| **Validation (27 pages)** | 27 (11.9%) | 2,575 `EVA` (2,569 clean; 2,569 boxed on 27 scans; 22,996 combined 79-page `STA1`) | Out-of-sample dictionary-free compliance, frozen 4-class spatial odds, exogenous clearance, `MDL` & `TOST` | `f26r, f33v, f40r, f46v, f94r` *(100% within validation)* |
| **Blind test (22 pages)** | 22 (9.7%) | 2,369 `STA1` (21 prose pp. incl. 13 `H1` + 4 `H4`, +1 label page; 15% of 147-p. holdout) | Certified (6 `RFC 3161` TSAs, `2026-12-06T17:51Z`) single-shot aggregate check; zero subsequent queries | Logged in `blind_test_access_log_v1.yaml`; zero blind folio names or crops cited |
| **Unopened holdout (125 pages)** | 125 (55.3%) | Unparsed (`32 + 30 + 30 + 21 + 12` pages; 85% of 147-p. holdout) | Runtime-guarded empty `publication/frozen_unopened_125/` throughout all structural & boundary analyses | Zero pages accessed (0 / 125) |

---

## Supplementary Table 2 — Complete whole-stroke `STA1` to `EVA` and 11-class correspondence key

| Functional class | Structural role in planar topology | Frequent `STA1` codes (`c ≥ 25` on 79 open pp.) | Romanized `EVA` equivalents | 5-reader within-class disputes (`n = 1,195`) |
|:---:|---|---|---|:---:|
| **`Q`** | West entry chamber (99.6% → O, 0.0% word-final) | `D1` | `q` | 0 |
| **`S`** | North rim / minor exit (53% initial, `71% → O/A`, 2.4% ends) | `C2` *(+ rare `C3`)* | `s` | 0 |
| **`O`** | Left vertical bridge (`q→o`, `e⇒o` eyelid glide, `o→l/r/in`, 2.2% ends) | `A1, E1, F2` | `o, i, ii` *(standalone/bridge)* | 1 |
| **`A`** | Right vertical bridge (99.6% → N/L, `e⇒a` eyelid glide, < 1% ends) | `A3` | `a` | 0 |
| **`K`** | Upper tall-loop arch (`k/t` interior + `p/f` top-headroom plumes) | `Q1, Q2, P1, P2` *(+ `Qa, Pa`)* | `k, t, p, f` | 149 |
| **`C`** | Left central bench (`ch/sh` + compound `C+K` ligatures `U1, U2, T1, T2`) | `K1, L1` *(+ `U1, U2, T1, T2`)* | `ch, sh` *(+ `ckh, cth, cph, cfh`)* | 69 *(46 `C` + 23 `CK`)* |
| **`E`** | Central loop iris (1–3 loops; 94.0% from `C`, 98.3% → D, 99.9% → Y) | `J1, K2, M1` | `e, ee, eee` | 97 |
| **`D`** | Lower bridge (`d`; steps to `-y`, `a`, 1.5% ends or halts as pre-exit stub) | `B1` | `d` | 0 |
| **`Y`** | Right central exit (43.9% of all word endings; 90.1% immediate stop) | `A2` | `-y` | 0 |
| **`L`** | Bottom rim exit (31.9% of word endings; `-l/-r` + `-m` curl) | `B2, C1, B3` | `-l, -r, -m` | 20 |
| **`N`** | East rim exit (17.4% of word endings; minim groups + `-g` curl) | `F1, G1, H1, B4` | `-in, -iin, -iiin, -g` | 859 |

## Supplementary Table 3 — External historical and typological benchmark archives

| Corpus / Benchmark | Language & century | Size evaluated | Physical layout / diplomatic fidelity | Source repository & persistent identifier |
| --- | --- | --- | --- | --- |
| **CATMuS / HTRomance Latin** | Medieval Latin (`12th–15th c.`) | 27 abbr. MSS (108,836 w.); 83 line-wrap MSS (25,410 w.) | Physical line wraps + unexpanded suspension glyphs | Zenodo `10.5281/zenodo.8288817` (Clérice et al. 2024 [38]; Glaise et al. 2023–2025 [23]) |
| **Stavronikita Collection 114** | Byzantine Greek (`14th–16th c.`) | 44 folios | Physical manuscript line wraps (`PAGE-XML` HTR ground truth) | Zenodo `10.5281/zenodo.5578251` (Pratikakis et al. 2021 [46]) |
| **Nuremberg Letterbooks** | Early New High German (`15th c.`) | 23,000-word window | Diplomatic `15th-c.` municipal chancellery transcriptions | Zenodo `10.5281/zenodo.13881575` (Mayr et al. 2024 [39]) |
| **Sofer Mahir (Add. 470)** | Medieval Hebrew (`14th–15th c.`) | 15,007 words | Unpointed consonantal abjad (`ALTO-XML` manuscript ground truth) | ACM 10.1145/3476887.3476896 (Stökl Ben Ezra et al. 2021 [40]) |
| **Henslow Medical Recipes** | Middle English (`14th c.`) | 16,805 words (23,000 w. +16 `CME` texts) | Contemporary vernacular medical & pharmaceutical receipt formulary | Univ. Michigan `CME` (`CME00012`, `quod.lib.umich.edu/c/cme/` [35]; Henslow 1899 [36]) |
| **Wellcome MS 5262, f. 27r** | Middle English (`c. 1400–1425`) | Visual codicological plate | Rubricated *Nym* (`Take`) recipe paragraph openers (CC BY 4.0) | Wellcome Collection `wellcomecollection.org/works/vr539bgv` [44] |
| **Apicius (*De Re Coquinaria*)** | Classical / Late Latin | 15,498 archive words (7,680 matched window; +2 Latin works) | Inflected recipe formulary (*The Latin Library*) | `thelatinlibrary.com` (Carey ed. [37]) |
| **HisCat (*Llibre dels Fets*)** | Medieval Catalan (`13th–14th c.`) | 23,000-word window | Historical Romance chronicle corpus | Zenodo `10.5281/zenodo.5615759` (Pujol i Campeny & Meelen 2021 [42]) |
| **Universal Dependencies v2.17** | Italian, French, Ancient Greek | 23,000-word windows | Standard treebank morphological & orthographic controls | `universaldependencies.org` (Nivre et al. 2020 [41]) |
| **Typological boundary controls** | Positional Latin & Mandarin Pinyin | 7,680 & 23,000 words | Synthetic strict positional allography (0.97 b) & tone finals (1.00 b) | Generated deterministically by reproduction pipeline |

---

## Supplementary Table 4 — Multi-lag left-margin, fixed-length right-margin and multi-scale cross-line verification matrices

| Verification battery | Stratum / Scale | Primary (79 open pp.) | Blind (22 pp.) | Historical manuscript benchmarks |
| --- | --- | --- | --- | --- |
| **Left-margin vertical lags (7-bin `Z`)** | `Lag 1 → Lag 2 → Lag 3` | -5.75 → +3.40 → -0.11 (`qo 0.46× → 2.04×`) | -3.68 → +0.01 → +0.26 (qo 0.0% L1) | Medieval Latin `HTR`: +1.91 → +2.55 → +2.78; Byzantine Greek `HTR`: +0.71 → +0.21 → +2.06 |
| **Fixed-length right-margin `-m/-g` (×)** | 2 / 3 / 4 / 5 / 6 / ≥7 chars | 31.8 / 19.9 / 19.9 / 39.0 / 34.0 / 37.8× *(all* $P \le 7.5 \times 10^{-33}$*)* | 2.0 / 3.4 / 11.0 / 9.8 / 16.4 / 17.9× *(*$P \le 0.022$ *for ≥3)* | Medieval Latin `HTR` (27 MSS, 108,836 w.) line-end abbreviation ratio: 0.97× (34.6% end vs 35.8% mid) |
| **Multi-scale line-break reset (`Z`)** | `1-char / 2-char / 11-class / top-100 word` | +1.64 / +0.30 / +0.07 / -0.92 | -0.80 / +0.05 / +0.37 / +0.08 | Medieval Latin `HTR` (83 MSS): +18.88 / +63.36 / +17.60 / +5.77; Byzantine Greek `HTR`: +8.98 / +6.62 / +9.00 / +3.17 |
| **Sequence entropy (`52 disc. → 27 val.`)** | `Unigram V_eff / Kneser–Ney bits/word (bits/line)` | Raw 901.9 / 11.09 (93.4); 4-slot 77.4 / 6.73 (64.0) | Split-frame `V_eff`: 40.4 primary / 48.5 blind | Latin *Apicius*: 327.5 / 8.61 (68.9); Collapsed `14th-c.` English: 375.4 / 9.31 (74.5); *Naibbe*: `10.81 (86.5)` |

---

## Supplementary Table 5 — Four-definition pre-gap stub sensitivity audit and transparent `f26r.7–9` inspection

Because the strict pre-gap test (16 / 18 = 88.9%) evaluates strictly non-exit words (ending on `Q, O, A, K, C, E` or `D`) while excluding single-character `s` stubs (which can act as a minor 2.4% exit) and short valid-exit tokens, the table below audits all 272 interior drawing-gap pairs (196 across the 79 open pages + 76 across the 22 blind pages in aggregate) across four nested stub definitions against the empirical split-word join baseline (67.5% of random internal word splits re-join to an attested corpus word, versus 4.01% for normal adjacent mid-line words):

| Pre-gap stub definition (79 open + 22 blind pp.) | Total pairs (`n`) | Unjoined across gap (`%`) | Binomial `P` vs 67.5% split null | Notes & exemplar inspection |
| --- | --- | --- | --- | --- |
| **A. Strictly non-exit stubs** *(ends on `Q, O, A, K, C, E, D`)* | 18 | **16 / 18 (88.9%)** | $1.14 \times 10^{-6}$ | 8 / 8 (100%) stubs of ≥ 3 chars across the 79 open pages never join (e.g., `f75v.12 keed ↔ sol`, 5/5 readers unanimous, `keedsol = 0×`) |
| **B. Non-exit OR 1-char stub** *(includes `s, r, y`)* | 33 | **29 / 33 (87.9%)** | $6.34 \times 10^{-11}$ | Captures bare `s ↔ aiin` on `f26r.7` (`saiin` attested 18×, one of the 4 attested joins under Definition B) |
| **C. Non-exit OR ≤ 2-char stub** *(includes `ok, dy, ol`)* | 66 | **60 / 66 (90.9%)** | $4.66 \times 10^{-23}$ | Captures `ok ↔ ol` (`f26r.8`, `okol = 12×`) and `dy ↔ dy` (`f26r.9`, `dydy = 7×`) |
| **D. All interior illustration gaps** | 272 | **265 / 272 (97.4%)** | 2.6% join rate | Lower than the 4.01% baseline concatenation rate of normal non-gap adjacent words |

*Audit note on `f26r.7–9` versus `f75v.12`:* Three consecutive lines on unseen validation herbal folio `f26r` (`f26r.7 s ↔ aiin`, `f26r.8 ok ↔ ol`, `f26r.9 dy ↔ dy`) represent a rare local cluster where short 1–2-character tokens straddling a botanical stem happen to spell attested short Voynich compounds (`saiin`, `okol`, `dydy`). Because `ok ↔ ol` is an ambiguous two-character stem-crossing example, **Fig. 5e** instead illustrates the 5 / 5-reader unanimous, zero-concatenation three-plus-character stub **`f75v.12` (`keed [K–E–D] ↔ sol [S–O–L]`, `keedsol = 0×`)**, while retaining the full four-definition sensitivity table here for complete transparency.

---

## Supplementary Fig. 1 — Minimalist fifteenth-century Euclidean compass-and-straightedge construction of the 11-class planar diagram

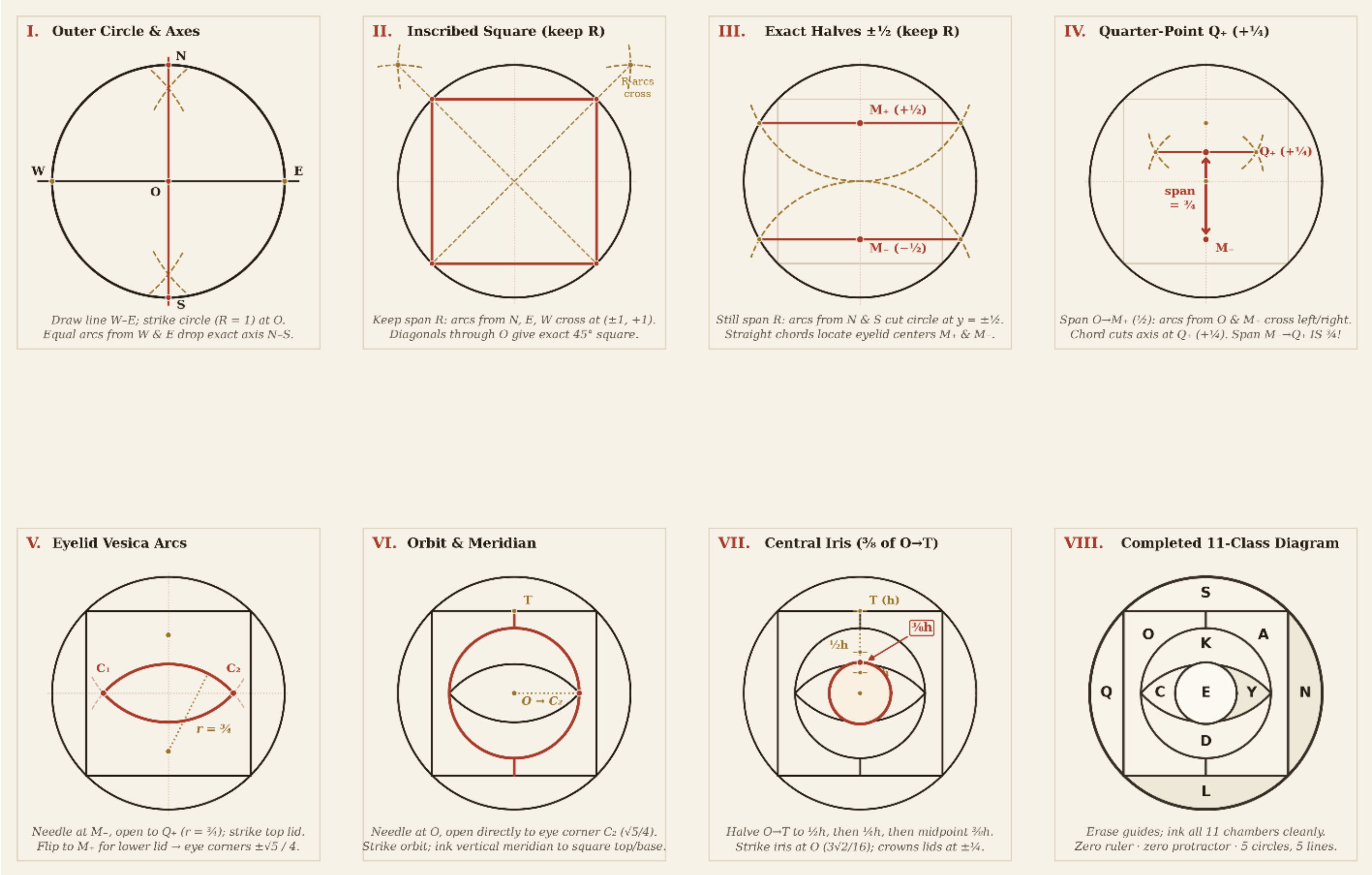

**Supplementary Fig. 1 | Pure fifteenth-century Euclidean compass-and-straightedge construction of the 11-class planar transition diagram.** Eight ruler-free, protractor-free steps (`Euclid, Elements I.10–I.11` [S1]) construct the exact #1 / 241,920 planar chamber topology using five circles and five straight lines: **I–III**, one single fixed compass span ($R = 1$) draws the outer circle, perpendicular diameters, inscribed $45°$ square and exact half-height chords $M_+ (+\frac{1}{2})$ and $M_- (-\frac{1}{2})$; **IV**, bisecting $O \to M_+$ marks quarter-point $Q_+ (+\frac{1}{4})$ so the span $M_- \to Q_+$ equals $r = \frac{3}{4}$ exactly; **V**, striking eyelid vesica arcs from $M_-$ and $M_+$ with span $r = \frac{3}{4}$ locates the eye corners at $\pm\sqrt{5} / 4$; **VI**, opening $O \to C_2$ strikes the orbital circle and inks the vertical meridian; **VII**, repeated bisection of $O \to T$ ($\frac{1}{2}h \to \frac{1}{4}h \to \frac{3}{8}h$) sets the central iris circle ($3\sqrt{2} / 16$); **VIII**, erasing guides leaves all eleven uniform chambers. This geometric construction demonstrates fifteenth-century craft constructibility and parsimony without claiming a surviving physical artifact.

---

## Supplementary Figs. 2–5 — Complete single-page discovery folio audits (`f75v`, `f116r`, `f78r` and `f114v`)

## Abruptly stopped words — Folio f75v

Supplementary Figure 2 · Hand 2 Balneological Baths (52-page discovery) · Complete audit of all 10 / 10 abruptly terminated tokens

**Folio f75v (345 clean words) — all 10/10 shown**

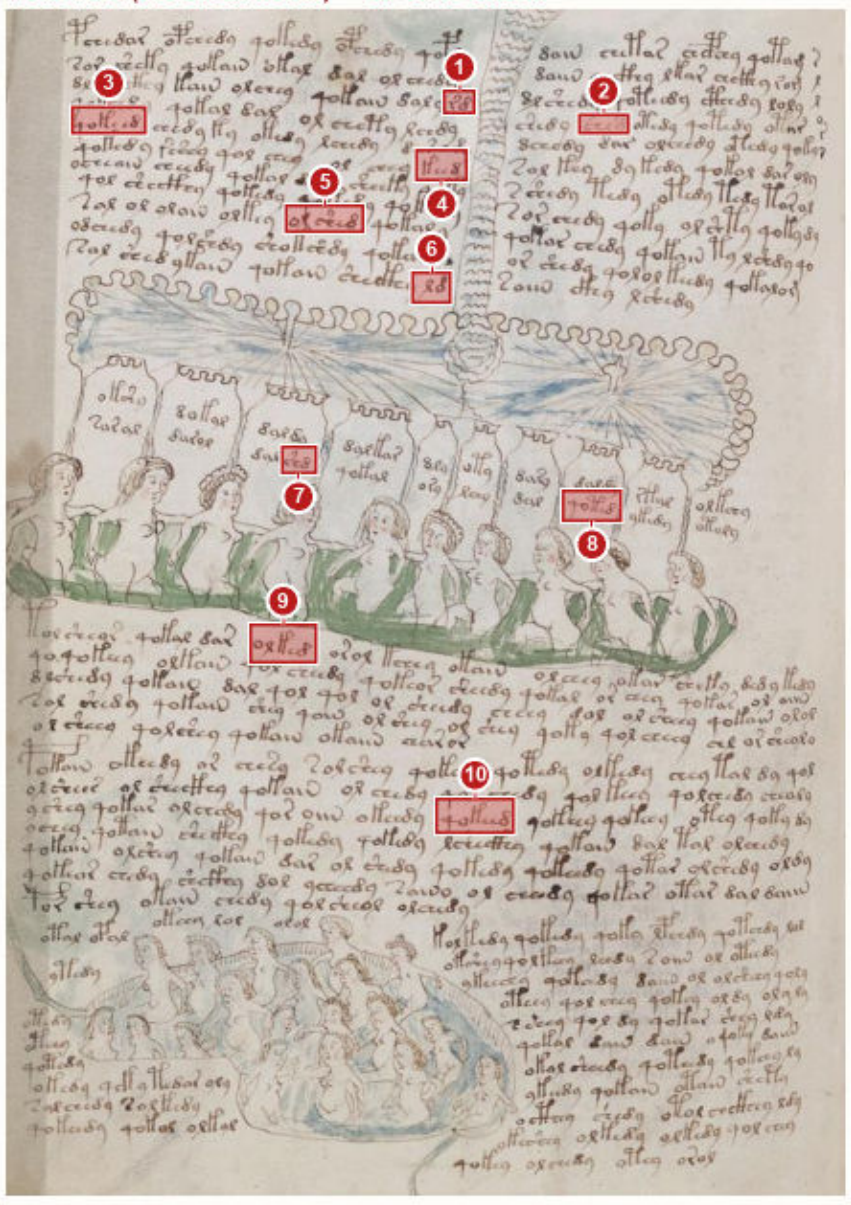

**11-class planar diagram — where each numbered word halts (1–10)**

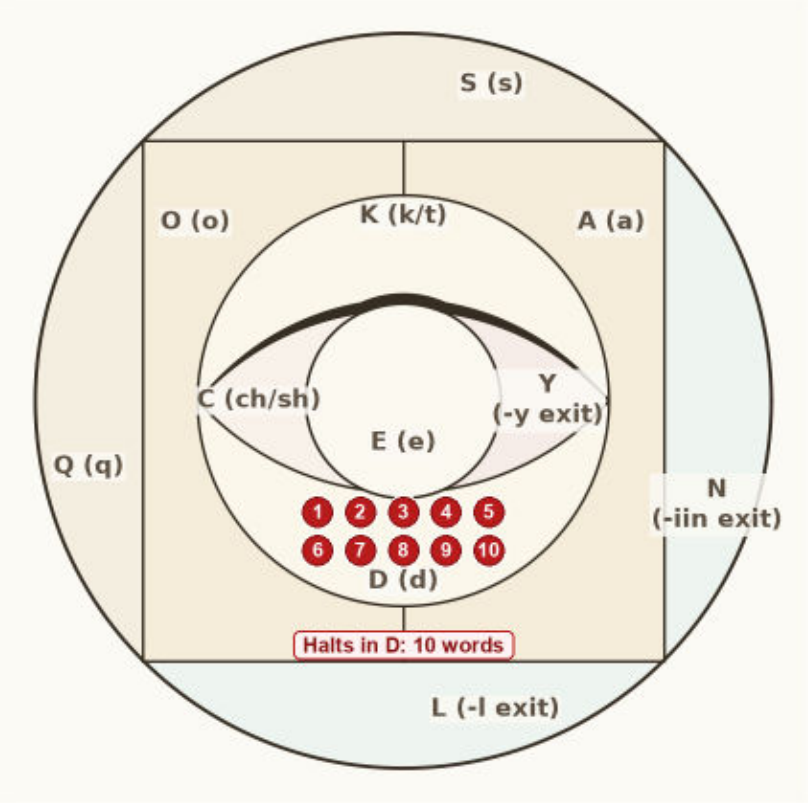

Analytical 11-state chamber map (Fig. 3), not a physical scribal tool.

### HOW TO READ THIS COMPLETE AUDIT

1. Every qualifying word (100%): All 10 abruptly stopped tokens on f75v are boxed in crimson on the scan and numbered at the exact chamber where they halt.

2. Left entropy: H (bits) and 2^H measure how many equally likely longer Voynich words in the 52-page discovery corpus share that cut-off prefix.

3. Two transcriptions: Each card compares the five-reader EVA edition against the independent whole-stroke (STA1 / RF1b) segmentation and glyph reading.

Selection & baseline: Curated discovery exemplar showing Hand 2 writing across painted green bath conduits: 6 of 10 stops halt right beside green pipework or a line wall, every single one stranding cleanly on internal chamber D. Page rate 2.9% vs. discovery 1.9% / validation 2.4%.

### 1 rd (f75v.5[6])

**11-cl: L·D | Halts at D · 6 exits**

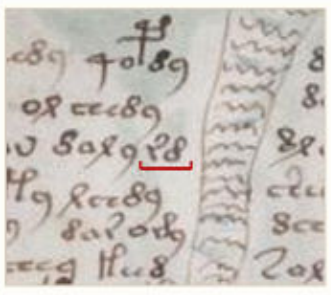

Halts at internal chamber D (L → D) without reaching any exit gate (-y, -l/-r, or -iin); stops 5 px before painted bath conduit or figure.

**Left entropy: 0 exact discovery (52 pp.) extensions match 'rd'; 6 legal planar exit continuations stay open (-os, -ol, -an).**

Readings: 2/5 EVA readers (C,F,H,U,V) agree; STA1 records the exact same boundary and atoms (C1·B1).

### 2 ched (f75v.7[7])

**11-cl: C·E·D | Halts at D · 2^H=3.2**

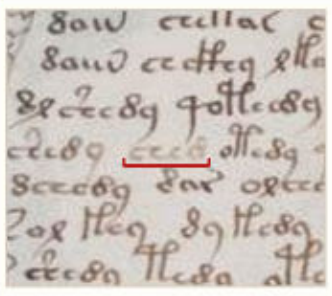

Halts at internal chamber D (C → E → D) without reaching any exit gate (-y, -l/-r, or -iin); stops mid-line with 165 px clear ahead and no erasure.

**Left entropy: 1.66 bits (3.2 effective choices; 35 discovery (52 pp.) continuations), led by chedy (420×), chedar (26×), chedaiin (23×).**

Readings: 5/5 EVA readers (C,F,H,U,V) agree; STA1 records the exact same boundary and atoms (K1·J1·B1).

### 3 qokeed (f75v.10[0])

**11-cl: Q·O·K·E·D | Halts at D · 2^H=1.3**

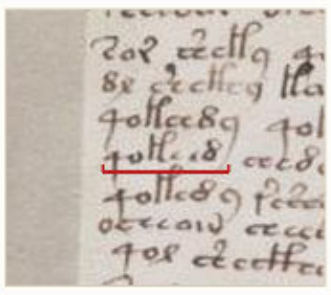

Halts at internal chamber D (Q → O → K → E → D) without reaching any exit gate (-y, -l/-r, or -iin); stops as a standalone line-initial stub (253 px clear ahead, no erasure).

**Left entropy: 0.37 bits (1.3 effective choices; 7 discovery (52 pp.) continuations), led by qokeedy (295×), qokeedar (5×), qokeedal (3×).**

Readings: 5/5 EVA readers (C,F,H,U,V) agree; STA1 records the exact same boundary and atoms (D1·A1·Q1·K2·B1).

### 4 keed (f75v.12[6])

**11-cl: K·E·D | Halts at D · 2^H=1.8**

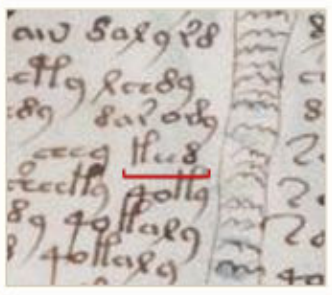

Halts at internal chamber D (K → E → D) without reaching any exit gate (-y, -l/-r, or -iin); stops 17 px before painted bath conduit or figure.

**Left entropy: 0.88 bits (1.8 effective choices; 6 discovery (52 pp.) continuations), led by keedy (44×), keedal (2×), keedain (2×).**

Readings: 5/5 EVA readers (C,F,H,U,V) agree; STA1 records the exact same boundary and atoms (Q1·K2·B1).

### 5 olshed (f75v.15[4])

**11-cl: O·L·C·E·D | Halts at D · 2^H=1.0**

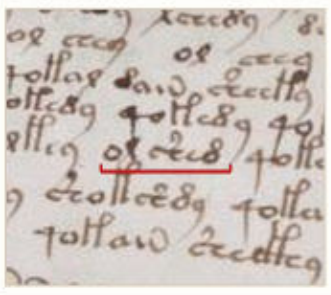

Halts at internal chamber D (O → L → C → E → D) without reaching any exit gate (-y, -l/-r, or -iin); stops mid-line with 70 px clear ahead and no erasure.

**Left entropy: 0.00 bits (1.0 effective choices; 1 discovery (52 pp.) continuation), led by olshedy (21×).**

Readings: 4/5 EVA readers (C,F,H,U,V) keep 'olshed' together, whereas STA1 splits a space between 'ol' and 'shed' (A1·B2 , Lb·J1·B1).

### 6 ld (f75v.17[4])

**11-cl: L·D | Halts at D · 2^H=5.4**

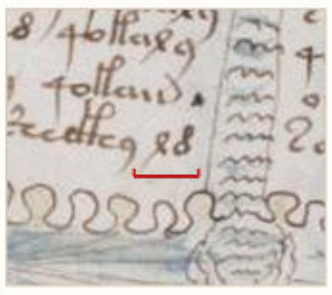

Halts at internal chamber D (L → D) without reaching any exit gate (-y, -l/-r, or -iin); stops 4 px before painted bath conduit or figure.

**Left entropy: 2.42 bits (5.4 effective choices; 11 discovery (52 pp.) continuations), led by ldy (18×), ldar (3×), ldaiin (3×).**

Readings: 5/5 EVA readers (C,F,H,U,V) agree; STA1 records the exact same boundary and atoms (B2·B1).

### 7 shd (f75v.23[1])

**11-cl: C·D | Halts at D · 2^H=5.9**

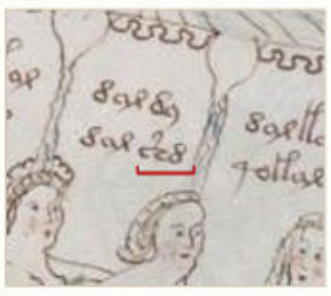

Halts at internal chamber D (C → D) without reaching any exit gate (-y, -l/-r, or -iin); stops 4 px before painted bath conduit or figure.

**Left entropy: 2.55 bits (5.9 effective choices; 14 discovery (52 pp.) continuations), led by shdy (25×), shdar (7×), shdal (4×).**

Readings: 2/3 EVA readers (H,U,V) read 'dal.shd', whereas STA1 (with label) merges 'dalshd' (B1·A3·B2·L1·B1).

### 8 qoted (f75v.33[0])

**11-cl: Q·O·K·E·D | Halts at D · 2^H=2.0**

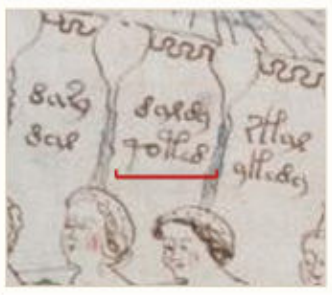

Halts at internal chamber D (Q → O → K → E → D) without reaching any exit gate (-y, -l/-r, or -iin); stops 4 px before painted bath conduit or figure.

**Left entropy: 1.02 bits (2.0 effective choices; 10 discovery (52 pp.) continuations), led by qotedy (79×), qotedal (3×), qotedor (2×).**

Readings: 3/3 EVA readers (H,U,V) read 'qoted'; STA1 (with adjacent label) confirms D1·A1·Q2·J1·B1.

### 9 olked (f75v.38[4])

**11-cl: O·L·K·E·D | Halts at D · 2^H=1.2**

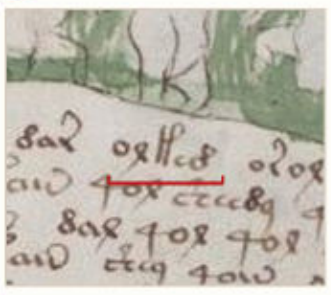

Halts at internal chamber D (O → L → K → E → D) without reaching any exit gate (-y, -l/-r, or -iin); stops 9 px before painted bath conduit or figure.

**Left entropy: 0.23 bits (1.2 effective choices; 2 discovery (52 pp.) continuations), led by olkedy (26×), olkedaiin (1×).**

Readings: 5/5 EVA readers (C,F,H,U,V) agree; STA1 records the exact same boundary and atoms (A1·B2·Q1·J1·B1).

### 10 qokeed (f75v.45[6])

**11-cl: Q·O·K·E·D | Halts at D · 2^H=1.3**

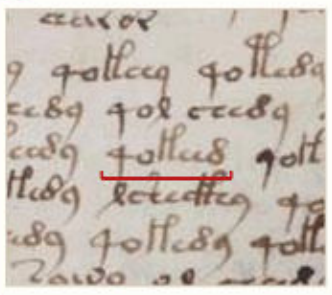

Halts at internal chamber D (Q → O → K → E → D) without reaching any exit gate (-y, -l/-r, or -iin); stops mid-line with 252 px clear ahead and no erasure.

**Left entropy: 0.37 bits (1.3 effective choices; 7 discovery (52 pp.) continuations), led by qokeedy (295×), qokeedar (5×), qokeedal (3×).**

Readings: 4/5 EVA readers (C,F,H,U,V) agree; STA1 records the exact same boundary and atoms (D1·A1·Q1·K2·B1).

Source: Yale Beinecke MS 408 f75v (https://collections.library.yale.edu/catalog/2002046) (public domain) · Partition: 52-page discovery · SHA 5719a6c3d348 · Baselines: 52 discovery (20,490) / 27 unseen val. (2,569 clean words)

**Supplementary Fig. 2 | Complete single-page audit of all 10 / 10 exitless partial walks on discovery folio `f75v` (Hand 2, balneological section).** Full-page 300-DPI archival sheet pairing the annotated Yale Beinecke MS 408 scan (1–10) and chamber-stop diagram with individual 2.5× raw ink crops, stopping chambers (10 / 10 in `D`, 6 / 10 flush ≤ 17 px before painted bath conduits or nymph figures, including `f75v.12 keed ↔ sol`), continuation entropies (`H`, `2^H`) and five-reader `EVA` versus whole-stroke `STA1` readings [6, 11, 12].

## Abruptly stopped words — Folio f116r

Supplementary Figure 3 · Hand 3 Starred Recipes (52-page discovery) · Complete audit of all 7 / 7 abruptly terminated tokens

**Folio f116r (537 clean words) — all 7/7 shown**

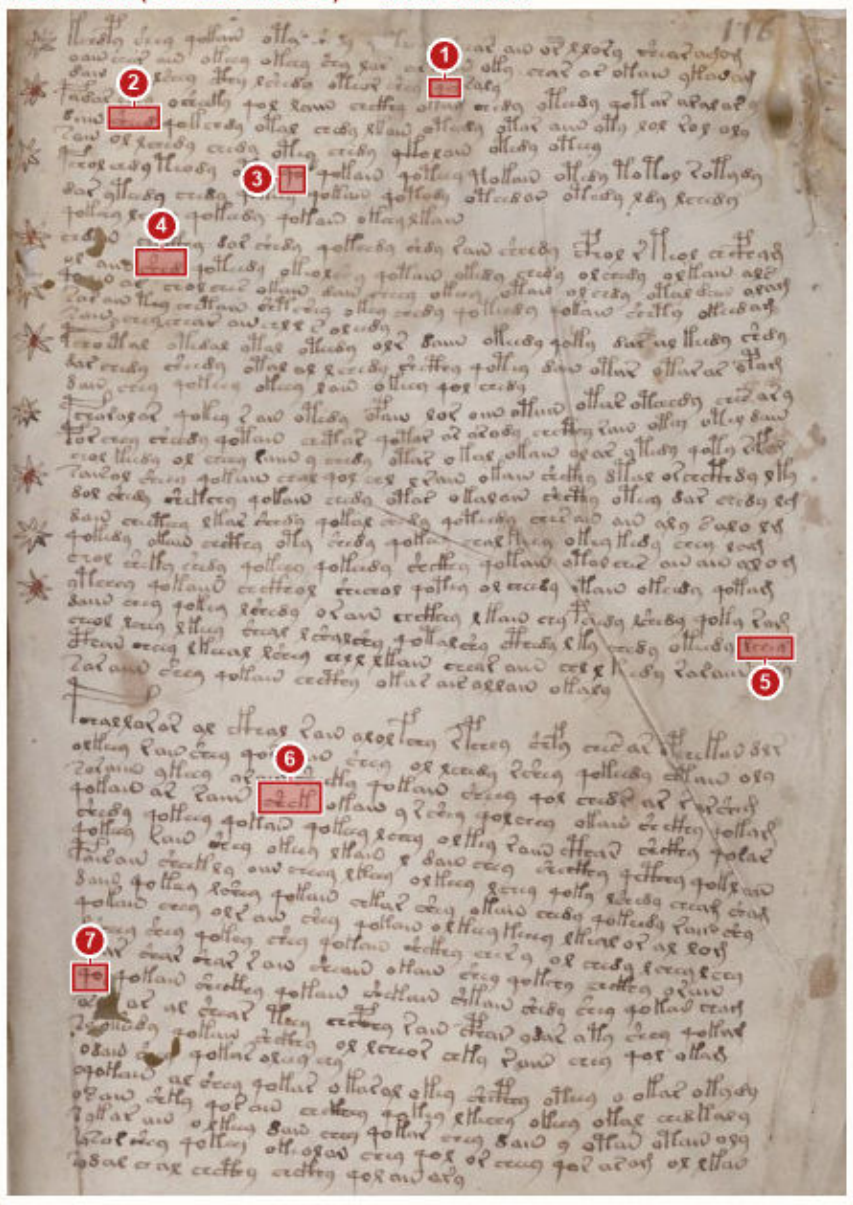

**11-class planar diagram — where each numbered word halts (1–7)**

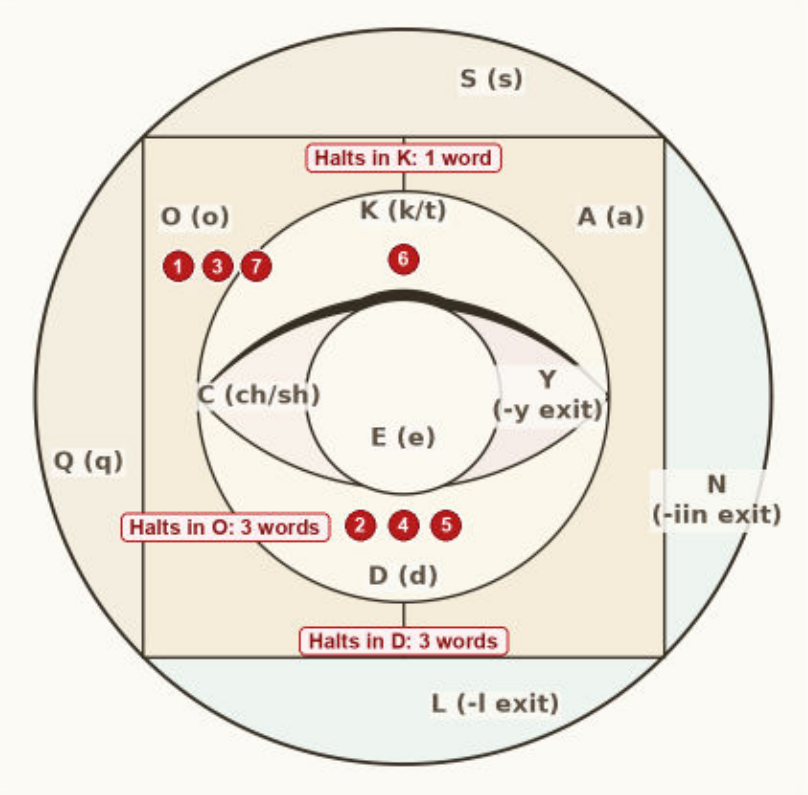

Analytical 11-state chamber map (Fig. 3), not a physical scribal tool.

### HOW TO READ THIS COMPLETE AUDIT

1. Every qualifying word (100%): All 7 abruptly stopped tokens on f116r are boxed in crimson on the scan and numbered at the exact chamber where they halt.
2. Left entropy: H (bits) and $2^H$ measure how many equally likely longer Voynich words in the 52-page discovery corpus share that cut-off prefix.
3. Two transcriptions: Each card compares the five-reader EVA edition against the independent whole-stroke (STA1 / RF1b) segmentation and glyph reading.

### 1 qo (f116r.3[7])

**11-cl: Q·O | Halts at O · $2^H=83.6$**

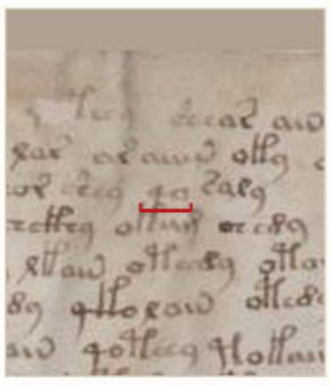

Halts at internal chamber O (Q → O) without reaching any exit gate (-y, -l/-r, or -iin); stops mid-line with 232 px clear ahead and no erasure.

**Left entropy: 6.39 bits (83.6 effective choices; 511 discovery (52 pp.) continuations), led by qokeedy (295×), qokain (272×), qokeey (266×).**

Readings: 2/2 EVA readers (F,H) agree; STA1 records the exact same boundary and atoms (D1·A1).

### 2 sheed (f116r.5[1])

**11-cl: C·E·D | Halts at D · $2^H=1.2$**

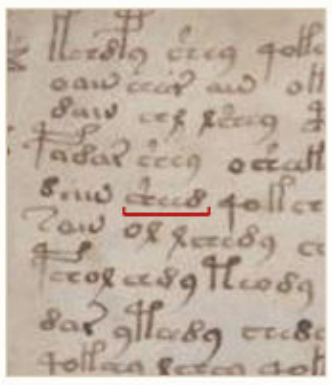

Halts at internal chamber D (C → E → D) without reaching any exit gate (-y, -l/-r, or -iin); stops mid-line with 456 px clear ahead and no erasure.

**Left entropy: 0.30 bits (1.2 effective choices; 4 discovery (52 pp.) continuations), led by sheedy (74×), sheedain (1×), sheedar (1×).**

Readings: 2/2 EVA readers (F,H) agree; STA1 records the exact same boundary and atoms (L1·K2·B1).

### 3 qo (f116r.7[4])

**11-cl: Q·O | Halts at O · $2^H=83.6$**

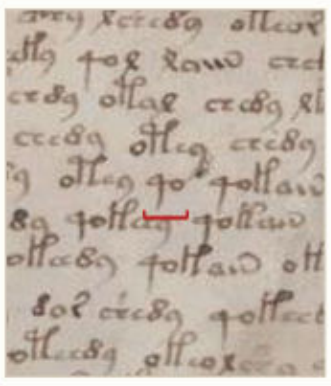

Halts at internal chamber O (Q → O) without reaching any exit gate (-y, -l/-r, or -iin); stops mid-line with 373 px clear ahead and no erasure.

**Left entropy: 6.39 bits (83.6 effective choices; 511 discovery (52 pp.) continuations), led by qokeedy (295×), qokain (272×), qokeey (266×).**

Readings: 2/2 EVA readers (F,H) agree; STA1 records the exact same boundary and atoms (D1·A1).

### 4 shed (f116r.11[2])

**11-cl: C·E·D | Halts at D · $2^H=1.8$**

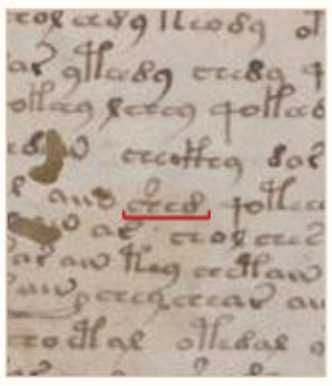

Halts at internal chamber D (C → E → D) without reaching any exit gate (-y, -l/-r, or -iin); stops mid-line with 501 px clear ahead and no erasure.

**Left entropy: 0.85 bits (1.8 effective choices; 17 discovery (52 pp.) continuations), led by shedy (378×), shedain (10×), shedal (10×).**

Readings: 2/2 EVA readers (F,H) agree; STA1 records the exact same boundary and atoms (L1·J1·B1).

### 5 lched (f116r.28[10])

**11-cl: L·C·E·D | Halts at D · $2^H=1.4$**

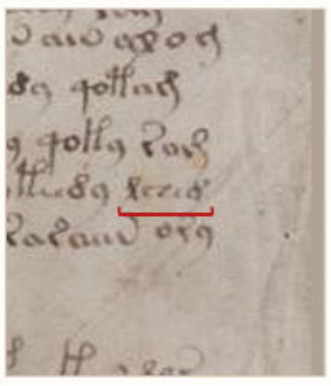

Halts at internal chamber D (L → C → E → D) without reaching any exit gate (-y, -l/-r, or -iin); cuts off at the right margin (0 px from wall).

**Left entropy: 0.44 bits (1.4 effective choices; 6 discovery (52 pp.) continuations), led by lchedy (116×), lchedam (2×), lchedar (2×).**

Readings: 2/2 EVA readers (F,H) agree; STA1 records the exact same boundary and atoms (B2·K1·J1·B1).

### 6 shek (f116r.34[3])

**11-cl: C·E·K | Halts at K · $2^H=7.7$**

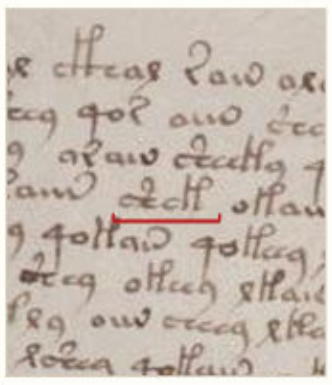

Halts at internal chamber K (C → E → K) without reaching any exit gate (-y, -l/-r, or -iin); stops mid-line with 399 px clear ahead and no erasure.

**Left entropy: 2.94 bits (7.7 effective choices; 18 discovery (52 pp.) continuations), led by sheky (24×), shekain (3×), shekal (2×).**

Readings: 2/2 EVA readers (F,H) agree; STA1 records the exact same boundary and atoms (L1·J1·Q1).

### 7 qo (f116r.42[0])

**11-cl: Q·O | Halts at O · $2^H=83.6$**

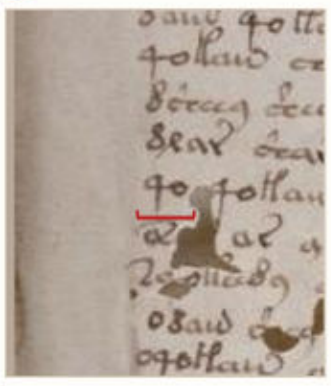

Halts at internal chamber O (Q → O) without reaching any exit gate (-y, -l/-r, or -iin); stops as a standalone line-initial stub (533 px clear ahead, no erasure).

**Left entropy: 6.39 bits (83.6 effective choices; 511 discovery (52 pp.) continuations), led by qokeedy (295×), qokain (272×), qokeey (266×).**

Readings: 2/2 EVA readers (F,H) agree; STA1 records the exact same boundary and atoms (D1·A1).

### FOLIO F116R AUDIT SUMMARY & BASELINES

Selection disclosure: Hand 3's cleanest dense-prose contrast to f75v: captures stops at three separate internal chambers (O, K, D), including bare two-letter 'qo' stubs ($2^H = 83.6$) and a 0-px margin cutoff ('lched'), with 7/7 STA1 match.

Rates & governance: This page has 7 / 537 clean words (1.3%), compared with 1.9% across the 52 discovery pages and 2.4% across the 27 validation pages. Blind test (22 pp.) and the 125 sealed pages remain untouched.

Source: Yale Beinecke MS 408 f116r (https://collections.library.yale.edu/catalog/2002046) (public domain) · Partition: 52-page discovery · SHA 5719a6c3d348 · Baselines: 52 discovery (20,490) / 27 unseen val. (2,569 clean words)

**Supplementary Fig. 3 | Complete single-page audit of all 7 / 7 exitless partial walks on discovery folio `f116r` (Hand 3, starred recipe section).** Full-page 300-DPI archival sheet contrasting dense recipe text across three distinct internal stopping chambers (`O`: `qo ×3`, `2^H = 83.6`; `K`: `shek`, `2^H = 7.7`; `D`: `sheed, shed, lched`) with 7 / 7 exact `EVA`/`STA1` boundary agreement [6, 11, 12].

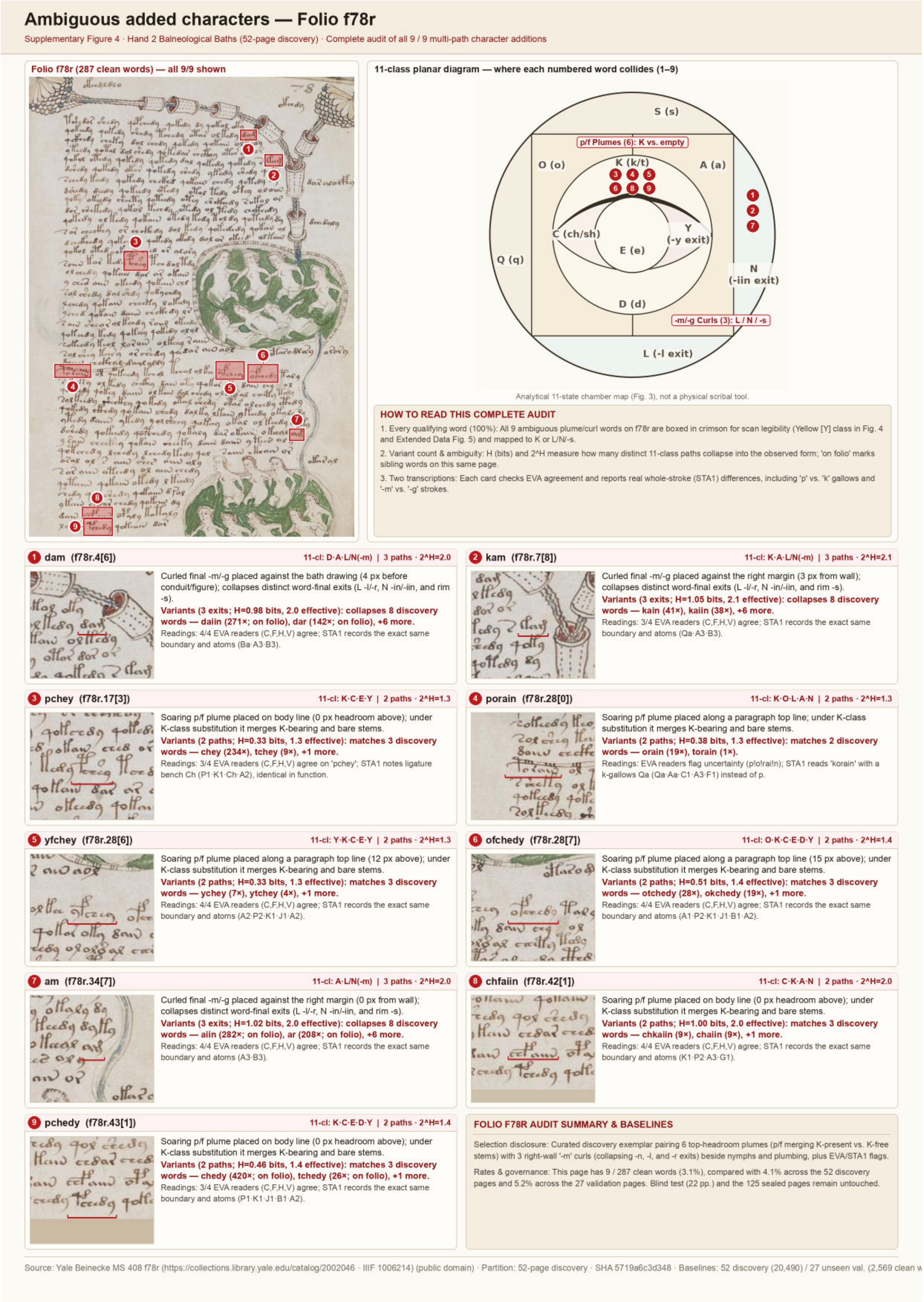

**Supplementary Fig. 4 | Complete single-page audit of all 9 / 9 multi-class ambiguous collisions on discovery folio `f78r` (Hand 2, balneological plumbing).** Full-page 300-DPI archival sheet pairing 6 top/pocket `p/f` plumes and 3 conduit-side or right-margin `—m` curls with same-folio sibling stems (`chedy, tchedy`) and explicit five-reader `EVA` versus `STA1` flags (highlighting `#4 porain` where `STA1` reads `k`-gallows `Qa` against ambiguous `EVA p`) [6, 11, 12].

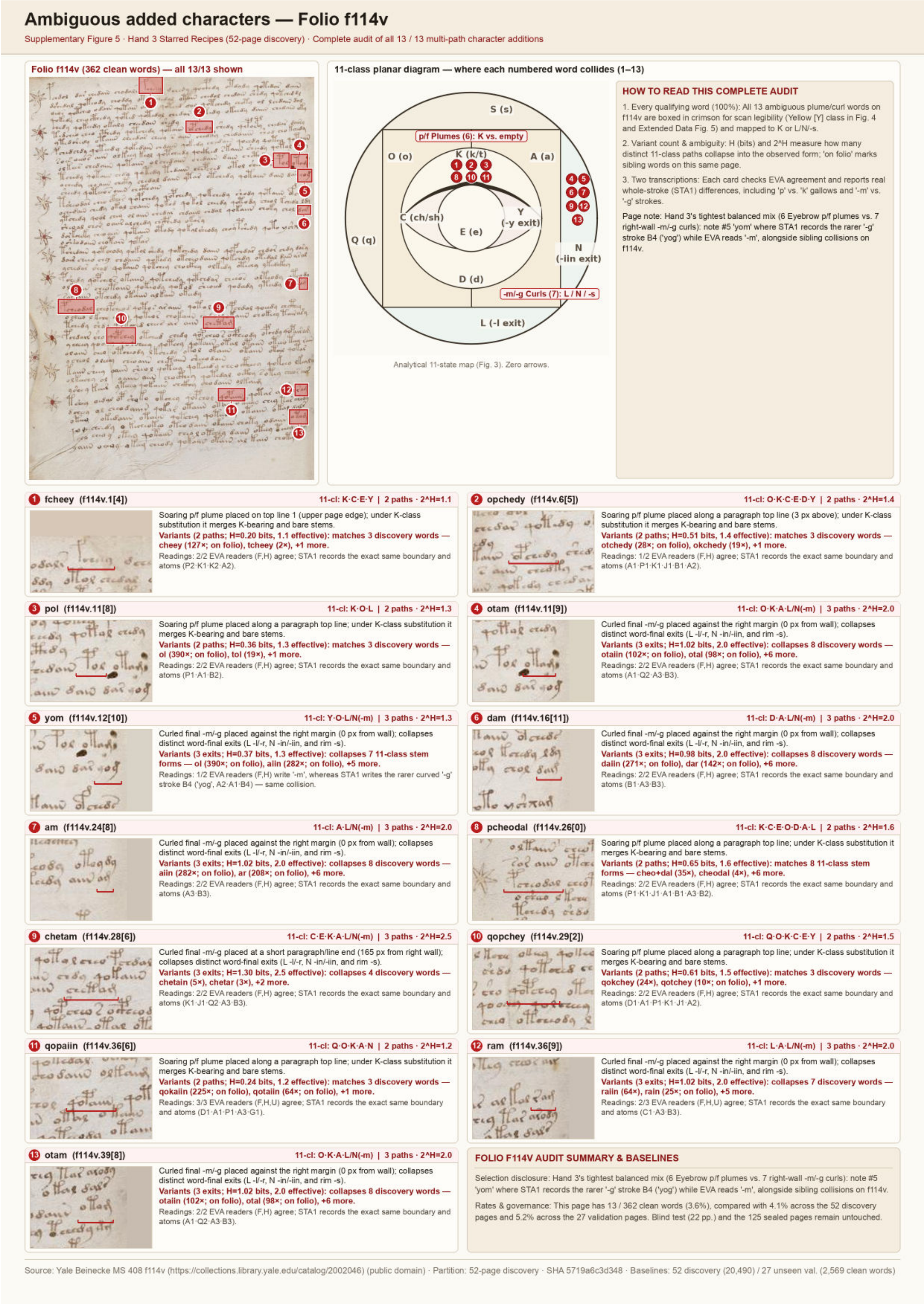

**Supplementary Fig. 5 | Complete single-page audit of all 13 / 13 multi-class ambiguous collisions on discovery folio `f114v` (Hand 3, starred recipe section).** Full-page 300-DPI archival sheet auditing 6 top-headroom `p/f` plumes and 7 right-margin `−m/−g` curls alongside same-folio sibling stems (`qokaiin, qotaiin`) and `EVA`/`STA1` comparisons (highlighting `#5 yom` where `STA1` records the rarer curved `−g` stroke `B4` while `EVA` reads `−m`) [6, 11, 12].

## Supplementary References

Bracketed numbers `[1]–[54]` correspond to the References and Methods references in the main article (`kummervold_voynich_codex.pdf`). Additional source cited in Supplementary Fig. 1: